\documentclass[11pt]{article}
\PassOptionsToPackage{hyphens}{url}
\usepackage[preprint]{acl}
\usepackage{times}
\DeclareMathSizes{10.95}{10.95}{8}{6}
\DeclareMathSizes{10}{10}{7}{6}
\DeclareMathSizes{9}{9}{6}{6}
\DeclareMathSizes{8}{8}{6}{6}
\usepackage{latexsym}
\usepackage[T1]{fontenc}
\usepackage[utf8]{inputenc}
\usepackage{amsmath,amsfonts,bm}

\newcommand{\DeltaSuff}{\Delta h_{\mathrm{suff}}}
\newcommand{\DeltaKo}{\Delta h_{\mathrm{ko}}}

\newcommand{\ExcessR}{\Delta r_{\mathrm{enc}}}
\newcommand{\CKAdeb}{\mathrm{CKA}_{\mathrm{deb}}}
\newcommand{\ObsC}{c_{\mathrm{obs}}}
\newcommand{\NullMean}{\bar c_{\pi}}
\newcommand{\ExcessC}{\Delta c_{\mathrm{RSA}}}

\newcommand{\GemmaFourSoftcapEnRatio}{1.54}
\newcommand{\GemmaFourSoftcapHeRatio}{1.97}
\newcommand{\ModOneAllLayerFamCeilPct}{85.0}
\newcommand{\ModOneLofoExcessMaxPct}{44.9}
\newcommand{\ModOneLofoExcessMinPct}{43.3}
\newcommand{\ModOneLofoTotalMaxPct}{67.4}
\newcommand{\ModOneLofoTotalMinPct}{63.6}
\newcommand{\ModOneNonIeAllLayerRho}{0.485}
\newcommand{\ModOneProcCentNmse}{+0.117}
\newcommand{\ModOneProcOrthNmse}{+0.132}
\newcommand{\ModOneProcRawNmse}{\ensuremath{-}2.643}
\newcommand{\ModOneStageTwoBaseMaxPct}{22.8}
\newcommand{\ModOneStageTwoBaseMinPct}{20.0}
\newcommand{\ModThreeEnDpartPctCeil}{23.6}
\newcommand{\ModThreeFrDpartPctCeil}{18.5}
\newcommand{\ModTwoEnAMean}{0.409}
\newcommand{\ModTwoEnConVsUnumP}{= 0.067}
\newcommand{\ModTwoEnSvaUnumPct}{38.4}
\newcommand{\ModTwoFiveLangCosMax}{0.490}
\newcommand{\ModTwoFiveLangCosMin}{0.357}
\newcommand{\ModTwoFiveLangRhoMax}{0.743}
\newcommand{\ModTwoFiveLangRhoMin}{0.510}
\newcommand{\ModTwoHeSvaUnumPct}{43.9}
\newcommand{\ModTwoOverlapPct}{3.0}
\newcommand{\ModTwoZhConUconPct}{15.7}
\newcommand{\NumBlockPerms}{1,000}
\newcommand{\NumClicsLangs}{59}
\newcommand{\NumClicsStrictLangs}{43}
\newcommand{\NumClicsTopPairs}{150}
\newcommand{\NumClicsValidPairs}{1,643}
\newcommand{\NumConfounds}{12}
\newcommand{\NumDirectSpanLangs}{34}
\newcommand{\NumDisjointSpanLangs}{29}
\newcommand{\NumEngClusters}{12}
\newcommand{\NumEngPerms}{4,096}
\newcommand{\NumFamilies}{5}
\newcommand{\NumFamilyPairs}{10}
\newcommand{\NumFloresLangs}{52}
\newcommand{\NumFloresScripts}{21}
\newcommand{\NumFunnelLangs}{16}
\newcommand{\NumGemmaSoftcap}{30.0}
\newcommand{\NumGenderCrossPairs}{12}
\newcommand{\NumHebrewConfigs}{415}
\newcommand{\NumKnockoutMaxK}{2,000}
\newcommand{\NumLangFamilies}{24}
\newcommand{\NumLangPairs}{1,770}
\newcommand{\NumLanguages}{60}
\newcommand{\NumLoloLangs}{15}
\newcommand{\NumLppCn}{35}
\newcommand{\NumLppEn}{49}
\newcommand{\NumLppFr}{28}
\newcommand{\NumLppTotal}{112}
\newcommand{\NumModels}{11}
\newcommand{\NumNodePerms}{10,000}
\newcommand{\NumOofBrainLangs}{59}
\newcommand{\NumOofConceptLangs}{53}
\newcommand{\NumOofOrthogonalLangs}{58}
\newcommand{\NumOrthDirs}{8}
\newcommand{\NumSchaeferParcels}{1000}
\newcommand{\NumSeegContacts}{1,407}
\newcommand{\NumSeegHz}{4}
\newcommand{\NumSeegPatients}{21}
\newcommand{\NumSeegSentences}{100}
\newcommand{\NumSeegStructures}{12}
\newcommand{\NumSemCategories}{6}
\newcommand{\NumSvaCrossPairs}{30}
\newcommand{\NumSvaLangs}{6}
\newcommand{\NumSvaNonEnPairs}{20}
\newcommand{\NumTopIscParcels}{100}
\newcommand{\NumTotalLayers}{434}
\newcommand{\NumWalsGenera}{44}
\newcommand{\NumWalsValidPairs}{1,765}
\newcommand{\NumYeoNetworks}{17}
\newcommand{\StabLppDmnMean}{+0.0032}
\newcommand{\StabLppDmnSd}{0.0002}
\newcommand{\StabLppStsMean}{+0.0023}
\newcommand{\StabLppStsSd}{0.0001}
\newcommand{\StabSeegAssocMean}{+1.3}
\newcommand{\StabSeegAssocSd}{0.6}
\newcommand{\StepTwoFourSeegAssocPct}{+1.82}
\newcommand{\StepTwoFourSeegKminHigh}{376}
\newcommand{\StepTwoFourSeegKminLow}{269}
\newcommand{\StepTwoFourSeegSlotAudPct}{+2.57}
\newcommand{\StepTwoFourTrwDidDmn}{+0.0033}
\newcommand{\StepTwoOneDingCaseBeta}{+0.017}
\newcommand{\StepTwoOneFloresCaseBeta}{+0.060}
\newcommand{\StepTwoOneJlObsRatioPct}{97.6}
\newcommand{\StepTwoOneSentClicsRho}{0.056}
\newcommand{\StepTwoOneSpanClicsRho}{0.159}
\newcommand{\StepTwoThreeGenNumJaccard}{0.067}
\newcommand{\StepTwoThreeGenPureUgen}{0.172}
\newcommand{\StepTwoThreeGenPureUnum}{0.013}
\newcommand{\StepTwoThreeRoleProbeAcc}{73.9}
\newcommand{\StepTwoThreeSvaNonEnPct}{21.6}
\newcommand{\StepTwoThreeVpHeUcon}{0.067}
\newcommand{\StepTwoThreeVpHeUnum}{0.027}
\newcommand{\StepTwoTwoXlingMatchedMedKcon}{75.9}
\newcommand{\StepTwoTwoXlingMatchedMedKnum}{12.1}
\newcommand{\SubspacePctWidth}{2.0}
\newcommand{\WbFmriMaxSharedPct}{29.1}
\newcommand{\WbFmriMaxSpecPct}{12.8}
\newcommand{\WbSeegIfgPct}{+4.0}

\usepackage{amsmath,amssymb,booktabs,graphicx,float,placeins,stfloats,xcolor,xurl,longtable,array}
\usepackage[shrink=25,stretch=25]{microtype}
\hypersetup{pdfauthor={Jingmin An, Qian Wang, Fang Fang},pdftitle={How Language Models Reconcile Grammatical Diversity with Shared Human Meaning}}
\makeatletter
\g@addto@macro\normalsize{%
  \setlength\abovedisplayskip{3.0pt plus 5.0pt minus 1.0pt}%
  \setlength\belowdisplayskip{3.0pt plus 5.0pt minus 1.0pt}%
}
\makeatother

\providecommand{\ViewA}{\emph{Concept}}
\providecommand{\ViewB}{\emph{Subspace}}
\providecommand{\ViewC}{\emph{Rhythm}}

\newcommand{\papertitle}{How Language Models Reconcile Grammatical Diversity\\ with Shared Human Meaning}
\newcommand{\paperabstract}{Distant languages often put two meanings under one word (colexification), such as \emph{moon/month}, even when grammars differ. We ask whether \NumModels{} decoders of \NumFamilies{} model families build similar maps of \NumLanguages{} languages spanning \NumLangFamilies{} language families on six continents by word meaning (\ViewA{}), meaning with clause form (\ViewB{}), and word position (\ViewC{}). Ancestry, contact, script, and subwords explain about a fifth of the distance variation, but model families share much of the rest: \ViewA{} agrees outside Indo-European, and \ViewB{} tracks colexification and clausal syntax. In middle-layer edits, word meaning is spread over many units, but under fifteen units hold half of the feed-forward verb-number effect in English and Hebrew. A few hundred units shift roles averaged over \NumFunnelLangs{} languages and transfer number and inanimate gender where marked. Past timing and subwords, trilingual story fMRI follows each model's cross-family state (the part predicted by other families) more closely than family-specific states. On the primary Mandarin intracranial SEEG split, non-Mandarin \ViewA{} units beat syntax units in association cortex. Models may reconcile diverse grammars by spreading meaning widely beside compact grammar circuits. That cross-family state may offer a reference to compare how listeners' brains process speech across languages.}

\title{\papertitle}
\author{Jingmin An, Qian Wang$^{\dagger}$, Fang Fang$^{\dagger}$ \\[-1pt]
  Peking University {\small ($^{\dagger}$Corresponding authors)} \\[-1pt]
  \texttt{anjm@stu.pku.edu.cn}, \texttt{\{wangqianpsy, ffang\}@pku.edu.cn}}

\begin{document}
\maketitle
\begin{abstract}
\paperabstract\looseness=-1
\end{abstract}

\section{Introduction}
\label{sec:introduction}
Unrelated languages often map word meanings in the same way even with different grammars. Distant languages often place two meanings under one word (colexification; \citealp{list2016concepticon,rzymski2020clics3}), like \emph{moon/month} (Persian \emph{m\=ah}, Swahili \emph{mwezi}) or \emph{hand/arm} (Greek \emph{ch\'eri}, Vietnamese \emph{tay}), even when the grammars differ in case and order \citep{nichols1986head}. Multilingual models transfer across languages from unaligned text \citep{pires2019multilingual,conneau2020xlmr}, but it is unclear how one network organizes shared meaning across diverse grammars.

Work on single models found axes that are neutral to language in encoders \citep{chang2022geometry} and shared concept units in decoders \citep{riemenschneider2025crosslingual}. In historical linguistics, Galton's problem warns that similarities are likely traces of shared descent \citep{dunn2011evolved}. The traits of grammar in the databases \texttt{WALS} \citep{wals2020v4} and \texttt{Grambank} \citep{skirgard2023grambank} co-evolve along the family trees of \texttt{Glottolog} \citep{glottolog2026} and contact zones, and tokenizers add script and subword overlap. Single-model or raw comparisons are bound to mix ancestry- and subword-driven geometry with conceptual meaning shared by separate model families.

\begin{figure*}[t]
\centering
\includegraphics[width=\textwidth]{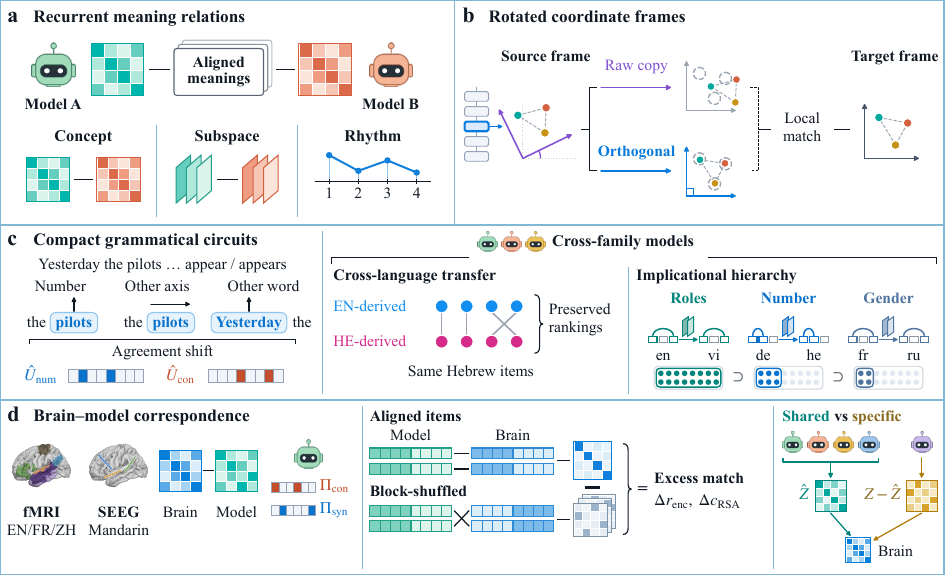}
\caption{Language maps in models, middle-layer edits, and cortical matches. \textbf{a},~Each model maps \NumLanguages{} languages from clauses and word lists by \ViewA{}, \ViewB{}, and four-word \ViewC{} for cross-model comparison. \textbf{b},~Direct copies from another language (purple) miss target states (dashed rings), but orthogonal alignment from other clauses (blue) comes closer. \textbf{c},~Edits on \emph{pilots} test verb-number preference against another axis and \emph{Yesterday} on number ($\hat{U}_{\mathrm{num}}$) or \ViewA{} ($\hat{U}_{\mathrm{con}}$) units (left). Middle and right panels compare rankings on Hebrew items and unit transfer for roles, number, and gender. \textbf{d},~Story fMRI and Mandarin SEEG match \ViewA{} ($\Pi_{\mathrm{con}}$) or syntax ($\Pi_{\mathrm{syn}}$) units above block-shuffled baselines ($\ExcessR$, $\ExcessC$; left, middle). At right, four families predict the fifth's state $Z$ as $\hat{Z}$ so $\hat{Z}$ and the rest $Z-\hat{Z}$ are each tested on cortex on their own.}
\label{fig:overview}
\end{figure*}

Similar distances between languages leave open which units a model uses for grammar. On English subject--verb agreement (SVA), \emph{the key near the cabinets} takes a singular verb for \emph{key} despite the closer plural \emph{cabinets} (an attractor; \citealp{bock1991broken,wagers2009agreement,linzen2016assessing,gulordava2018colorless}). Benchmarks extend those contrasts \citep{marvin2018targeted,mueller2020clams}, and Greenberg's Universal~36 (gender~${\Rightarrow}\,$number; \citealp{greenberg1963some}) implies that gender presupposes number. Because linear probes \citep{belinkov2022probing} and overlapping units \citep{kryvosheieva2026agreement} can reflect random subsets of a wide layer \citep{johnson1984extensions}, direct edits \citep{geiger2021causal} are needed to check if models separate wide conceptual subspaces from compact circuits for each grammar.

Listeners also integrate speech over nested temporal receptive windows (TRWs; \citealp{hasson2008hierarchy,lerner2011topographic,hasson2015hierarchical}), from one-second clauses in auditory cortex \citep{ding2016cortical} to full stories in frontal and default-mode regions \citep{lerner2011topographic}. Because most brain encoding studies fit one model in one language and raw fits are sensitive to pacing and subword rate, prior work has yet to check if cortex tracks the part of a state shared by model families or if conceptual units from other languages align with speech cortex in an unseen language.

Because descent, contact, and script make languages look alike, we test \NumLanguages{} languages covering \NumLangFamilies{} language families on six continents, where over nine in ten of the comparisons cross language-family lines (Figure~\ref{fig:overview}; Appendix~\ref{app:corpora}). In the \NumModels{} decoders of the \NumFamilies{} model families, we extract views of word meaning (\ViewA{}), meaning and clause structure (\ViewB{}), and word position (\ViewC{}), and regress descent, contact, script, and subwords out of the distances. Random sets of units match the \ViewA{} map nearly as well as chosen ones. We edit the middle layers to test how widely meaning and number are spread and if roles, number, and gender transfer. We fit the part of each model's internal state predicted by the other model families to trilingual fMRI, and non-Mandarin units to Mandarin stereoelectroencephalography (SEEG). We report three findings:

{\setlength{\topsep}{2.0pt plus 7.0pt minus 0.5pt}\setlength{\partopsep}{0pt}%
\begin{itemize}\setlength{\itemsep}{2.0pt plus 8.5pt minus 0.5pt}\setlength{\parskip}{0pt}

  \item \textbf{Separate model families build similar maps of how languages relate.} They agree on \ViewA{} distances (including outside Indo-European), and \ViewB{} distances recover colexification and clausal syntax, beyond about a fifth of the variation that is explained by ancestry, contact, script, and subwords.

  \item \textbf{Middle layers spread word meaning over far more units than verb agreement.} The effect of word-meaning edits holds after many units are removed (fewer removals when ordered on English), removing under fifteen units halves the number edit in English and Hebrew, and sets of a few hundred units shift roles on average and transfer marked number and inanimate gender.

  \item \textbf{Human speech cortex in different languages follows states shared across model families.} Past timing and subword controls, trilingual story fMRI fits the shared state $\hat{Z}$ better than the family-specific rest, and within $\hat{Z}$ \ViewA{} units are better matched to narrative areas than syntax units. Non-Mandarin \ViewA{} units show that advantage on the primary SEEG split in Mandarin association cortex.

\end{itemize}}

\section{Related Work}
\label{sec:related}
We build on alignment work suggesting that separate architectures arrive at correlated spaces with scale \citep{huh2024platonic}, enough for unsupervised translation of embeddings \citep{jha2025harnessing} but subject to the training objective \citep{ciernik2025objective}. Prior work is split on whether multilingual spaces reflect typology \citep[translation models;][]{malaviya2017typology} or family trees \citep[\texttt{mBERT};][]{rama2020probing}. Since shared ancestry and borrowing confound raw correlations (Bayesian models of descent and geography support only about a third of proposed universals; \citealp{verkerk2026constraints}), we regress those covariates out of the \NumLanguages{}-language distances of the five model families and test what they still share.

Because linear probes may memorize labels \citep{hewitt2019control} or decode features that are unused by the model \citep{elazar2021amnesic}, mechanistic studies instead edit single units \citep{vig2020mediation} or rotated subspaces \citep{geiger2024das} and recommend in-distribution edits over Gaussian noising \citep{zhang2024towards}. Earlier edits found shared units in \texttt{XGLM} but weak overlap in \texttt{mBERT} \citep{mueller2022causal}, and later work found that languages share a number direction \citep{ferrando2024similarity} and grammar features \citep{brinkmann2025shared}, depending on inflection \citep{gidi2026shared} and typology \citep{boguraev2026typological}. Because those studies analyzed each model on its own, we test if the five model families keep a wide conceptual space beside small circuits for grammar.

Earlier work showed that language models predict story fMRI and cortical recordings in line with their next-word prediction \citep{schrimpf2021language}, that this holds past architecture and training \citep{caucheteux2022brains}, and that listeners also predict words before onset \citep{goldstein2022shared}. Such fits transfer between languages in \emph{Le Petit Prince} fMRI \citep{zada2025shared} and drop across the brain once shared weights are ablated \citep{cui2026lesions}, but pacing is likely to inflate fits of untrained models \citep{hadidi2026spurious}. Since prior brain studies tested one model at a time, we test if the shared state beats residuals on SEEG, and on story fMRI under pacing and subword controls.

\section{Unified Framework}
\label{sec:framework}

\subsection{Models and Data}
\label{sec:framework_data}
We evaluate the \NumModels{} open decoders of the \NumFamilies{} families (Llama, Qwen, Mistral, Gemma, GLM; \citealp{grattafiori2024llama3,cui2023efficient,cui2024rethinking,deepseekai2025deepseekr1,qwen2024qwen25,yang2025qwen3,qwen2026qwen38,qiu2026qwen38,mistral2024nemo,gemmateam2024gemma2,gemmateam2026gemma4,glm2024chatglm}; Tables~\ref{tab:s_languages}--\ref{tab:s_models}), with map scores weighted equally by family in \texttt{bf16}/\texttt{fp32} (Appendix~\ref{app:reproducibility}).

Our text materials cover the \NumLanguages{} languages (\NumLangFamilies{} lineages) on four-word clauses (\citealp{ding2016cortical}, e.g., Mandarin \emph{q\`{\i}ch\={e} gu\v{a}iw\={a}n} `car turns a bend') and six-domain word lists (Table~\ref{tab:s_languages}), plus \NumFloresLangs{}-language \texttt{FLORES-200} \citep{goyal2022flores,nllb2022nolanguage} (parallel human translations) linked to \texttt{Glottolog} (family trees), \texttt{WALS} and \texttt{Grambank} (typological databases), and \texttt{CLICS\textsuperscript{3}} (colexification network; \citealp{rzymski2020clics3}). For edits, we built 864 English SVA items over 36 regular (\emph{pilot/pilots}), irregular (\emph{child/children}), and zero-plural (\emph{this/these sheep}) nouns in 24 frames with \emph{clearly} (e.g., `Yesterday the \emph{child} near the \emph{parents} \emph{clearly} \emph{appears/appear}'), English and Mandarin concept prompts, and the \NumFunnelLangs{}-language set (Tables~\ref{tab:s_hierarchy_16lang_causal}--\ref{tab:s_hierarchy_16lang_typology}, \ref{tab:s_multiscript_stimuli_part2}).

Two bilateral neural corpora test opposite ends of cortical integration, brief clauses and stories (Figures~\ref{fig:brain}a, \ref{fig:s_brain_loc}a). SEEG records the \NumSeegContacts{} contacts of $N=\NumSeegPatients{}$ Mandarin listeners on the \NumSeegSentences{} one-second (\NumSeegHz{} Hz) four-syllable clauses (\citealp{ding2016cortical}; five zones, \NumSeegStructures{} structures, and three 20-vs-20 trial splits, the first one primary; Appendix~\ref{app:neural_acquisition}). \emph{Le Petit Prince} (LPP) fMRI records $N=\NumLppTotal{}$ EN/FR/ZH listeners of the full story \citep{li2022petitprince,zada2025shared} in six networks of Schaefer-\NumSchaeferParcels{} atlas parcels (early auditory, superior temporal sulcus [STS] core, extended temporal, inferior frontal gyrus [IFG], default-mode [DMN], visual/somatomotor [V1/SM] control) and all \NumYeoNetworks{} Yeo networks \citep{yeo2011organization,schaefer2018local}.

\subsection{Cross-Lingual Geometry and Recovery}
\label{sec:framework_organization}
We first compare model geometry with language ancestry over the middle half of layers (\SubspacePctWidth{}\% of feed-forward [FFN] units per layer) after regressing out subwords per word (tokenizer fertility) and layer norms. For each of the \NumLanguages{} languages, \ViewA{} selects units $\hat{U}_{\mathrm{con}}$ that separate six word categories by activation magnitude for representational similarity analysis (RSA). \ViewB{} joins $\hat{U}_{\mathrm{con}}$ equally with syntax units $\hat{U}_{\mathrm{syn}}$ that separate clauses from word lists in signed states for debiased centered kernel alignment ($\CKAdeb$, a similarity score; \citealp{kornblith2019cka,song2012feature}; Table~\ref{tab:s_unit_metric}), and \ViewC{} uses four-word position profiles in text. Over the \NumLangPairs{} distances per model, we score cross-family recurrence and reliability:
\begin{align}
\delta^{\mathrm{Con}}_{\ell_1\ell_2} &= 1\!-\!r(\mathbf{q}_{\ell_1},\mathbf{q}_{\ell_2}),\;
\delta^{\mathrm{Rhy}}_{\ell_1\ell_2} = 1\!-\!r(t_{\ell_1},t_{\ell_2}), \nonumber\\
\delta^{\mathrm{Sub}}_{\ell_1\ell_2} &= 1 - \CKAdeb(X_{\ell_1},X_{\ell_2}), \label{eq:distances}\\
\mathrm{Rec} &= \tfrac{1}{10}\!\sum\nolimits_{F<G}\bar\rho_{FG}, \nonumber\\
\mathrm{Rel} &= \langle\rho(\boldsymbol{\delta}^{(m)}_{f},\boldsymbol{\delta}^{(m)}_{f'})\rangle, \label{eq:recurrence}
\end{align}
where $\mathbf{q}_\ell, t_\ell$ are clause dissimilarity vectors (Pearson $r$), $X_\ell$ is the \ViewB{} state matrix of language $\ell$, $\bar\rho_{FG}$ is the mean Spearman $\rho$ between families $F, G$, and $\boldsymbol{\delta}^{(m)}_{f}$ is model $m$'s distance vector on fold $f$ ($\mathrm{Rel}$ averages $f<f'$).

We regressed \NumConfounds{} genealogy, geography, script, and subword covariates out of the distances and divided cross-model agreement by the geometric mean of the two models' five-fold Spearman--Brown ceilings ($5\mathrm{Rel}/(1+4\mathrm{Rel})$; \citealp{spearman1910correlation}). We also fit an orthogonal rotation on other clauses to score recovery of rotated axes ($1-\mathrm{NMSE}$, $0$ for a shuffled target) against random sets. On \texttt{FLORES-200}, full clauses test \texttt{WALS} and \texttt{Grambank}, and separate-sentence spans where one concept appears alone test \texttt{CLICS\textsuperscript{3}} in \NumDisjointSpanLangs{} languages (Appendices~\ref{app:atlas_references}--\ref{app:perturbation}).

\subsection{Causal Edits Along the Grammatical Hierarchy}
\label{sec:framework_causal}
Because random sets also keep most passive distances, we edit English SVA and score correct minus wrong verb log-probability in nats. We fit a unit-length plural--singular direction $v$ (half-median step $\alpha$) on two noun classes and test on the third (one-sided sign-flips, max $p$ over the three classes in Holm correction; Appendix~\ref{app:causal_estimands}). \ViewA{} steering fits English category-contrast axes (animals/humans against artifacts/nature; \emph{hen}/\emph{car}) on four folds at full median step and scores per-token predicate drops (\emph{laid an egg} against \emph{turned the corner}) in Mandarin and out-of-fold English.

At the middle layer, we shift the subject state opposite its grammatical number along $v$ by step $\alpha$. We reuse out-of-fold $\hat{U}_{\mathrm{con}}$ and rank $\hat{U}_{\mathrm{num}}$, $\hat{U}_{\mathrm{role}}$, and $\hat{U}_{\mathrm{gen}}$ by each unit's down-projection alignment with $v$ or FFN output shift. Direct projection of $v$ onto any \SubspacePctWidth{}\% set $\mathcal{U}$ omits cosine rescaling to keep random sets free of off-axis amplification, and ablating up to \NumKnockoutMaxK{} top units measures the effect that remains and the units needed to halve it:
\begin{align}
\DeltaSuff(\mathcal{U}) &= \alpha Q_{\mathcal{U}} Q_{\mathcal{U}}^\top v, \nonumber\\
\DeltaKo(\mathcal{U}) &= \Delta h_{\mathrm{full}} - \Delta h_{\mathcal{U}}, \label{eq:edit}\\
A_{\mathrm{att}} &= \langle m_0 - m_\sigma \rangle, \nonumber\\
S_{\mathrm{sel}} &= \min\{\langle\bar m_\perp\!-\!m_\sigma\rangle,\langle m_o\!-\!m_\sigma\rangle\}, \label{eq:endpoints}
\end{align}
where $Q_{\mathcal{U}}$ is an orthonormal output basis of $\mathcal{U}$, $\Delta h_{\mathrm{full}}$ and $\Delta h_{\mathcal{U}}$ are full and subset FFN shifts scaled to $\|\Delta h_{\mathrm{full}}\|_2=\alpha$, and $\langle\cdot\rangle$ averages verb log-odds frames per noun ($m_0$ before, $m_\sigma$ after); per-noun $A_{\mathrm{att}}$ and minimum $S_{\mathrm{sel}}$ over orthogonal ($\bar m_\perp$) and \emph{Yesterday} ($m_o$) controls then average over 36 nouns (rescue: Appendix~\ref{app:causal_estimands}).

Because English lacks several grammatical distinctions, we grouped the \NumFunnelLangs{} languages along Greenberg's Universal~36 (gender~${\Rightarrow}\,$number). All \NumFunnelLangs{} mark roles, \NumSvaLangs{} mark nominative verb number (five lack verb number and five use other concord or alignment patterns; Table~\ref{tab:s_hierarchy_16lang_typology}), and we test inanimate adjective gender in French, Spanish, Russian, and Hebrew. We ran role swaps, verb-phrase edits, verb-number transfers among all \NumSvaLangs{} agreement languages, inanimate-gender transfers among these four, and item ranks in five languages, four from \texttt{CLAMS} \citep{mueller2020clams}, a test of minimal grammatical contrasts (Appendices~\ref{app:hebrew_transport}--\ref{app:direction_strength}).

\subsection{Cortical Alignment and Projection}
\label{sec:framework_brain}
We next test whether both the state shared by model families and non-Mandarin \ViewA{} units match human speech cortex. To keep pacing and subwords from inflating brain fits, we regressed timing and subwords out of the brain signals and the model states $Z$ out of fold (Appendix~\ref{app:neural}). A low-rank ridge projection from the other four families splits $Z$ into the shared state $\hat{Z}$ that they predict and the family-specific residual $Z-\hat{Z}$ (Appendices~\ref{app:neural_acquisition}--\ref{app:neural_lpp}). Because Mandarin lacks verb number, we projected non-overlapping, equal-width \ViewA{} ($\Pi_{\mathrm{con}}$) and syntax ($\Pi_{\mathrm{syn}}$) sets onto cortex: all-layer sets on story fMRI (Appendix~\ref{app:neural_trw}) and middle-layer sets $\Pi_{\mathrm{con}}=\hat{U}_{\mathrm{con}}\setminus\hat{U}_{\mathrm{syn}}$ and $\Pi_{\mathrm{syn}}=\hat{U}_{\mathrm{syn}}\setminus\hat{U}_{\mathrm{con}}$ from \NumOofBrainLangs{} non-Mandarin languages on slow ($\le\NumSeegHz{}$ Hz) and high-gamma (70--150 Hz) Mandarin SEEG (Appendix~\ref{app:neural_seeg_subspaces}). Over \NumBlockPerms{} block permutations and model Wilcoxon tests ($p_{\mathrm{two}}$), we score excess match above shuffled baselines and the shift above early auditory cortex (Tables~\ref{tab:s_fmri_trw_pooled}--\ref{tab:s_seeg_subspace_zones}):
\begin{align}
\ExcessR &= r_{\mathrm{obs}} - \bar r_\pi,\quad \ExcessC = \ObsC - \NullMean, \nonumber\\
\Delta_{\mathrm{TRW}} &= [\ExcessR(\Pi_{\mathrm{con}}) - \ExcessR(\Pi_{\mathrm{syn}})]_{\mathrm{net}} \nonumber\\
&- [\ExcessR(\Pi_{\mathrm{con}})\!-\!\ExcessR(\Pi_{\mathrm{syn}})]_{\mathrm{Aud}}, \label{eq:increment}
\end{align}
where $r_{\mathrm{obs}}, \bar r_\pi$ are observed and shuffled ridge correlations, $\ObsC, \NullMean$ are linear-kernel RSA scores on training PCs (count picked on inner folds; \citealp{kriegeskorte2008rsa,nili2014toolbox}; both divided by the ceiling only where marked \% ceiling), and $\Delta_{\mathrm{TRW}}$ is the raw \ViewA{} rise over auditory cortex.

\section{Results}
\label{sec:results}

\subsection{Model Families Build Similar Language Maps}
\label{sec:atlas_results}
\begin{figure*}[t]
\centering
\includegraphics[width=\textwidth]{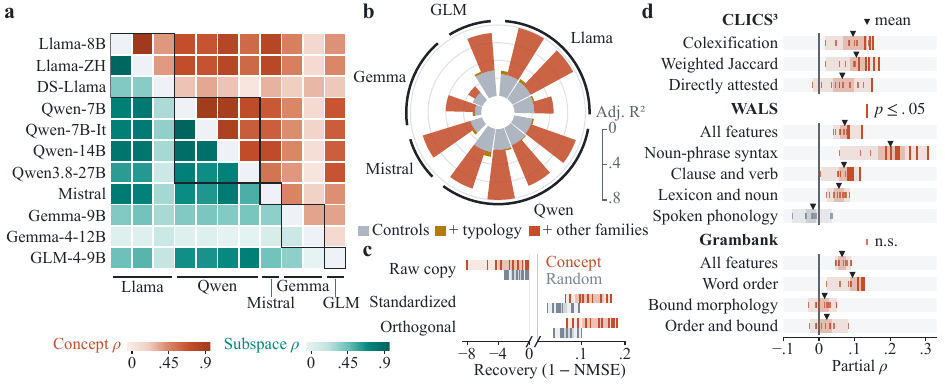}
\caption{Separate model families place languages at similar \ViewA{} distances. \textbf{a},~Agreement between models on \ViewA{} (coral) and \ViewB{} (teal) distances, boxed by family. \textbf{b},~Variance of \ViewA{} distances explained by the controls (grey) and after adding typology (ochre) or the other model families (coral). \textbf{c},~Recovery after copying, standardizing, or rotating states from another language, for \ViewA{} (coral) and random units (grey). \textbf{d},~Link between \ViewA{} distances and databases of meaning and grammar after the controls, with spoken phonology near zero. Ticks mark models (tall in \textbf{d} for $p_{\mathrm{two}}\le 0.05$), triangles mark means, and shading marks range and quartiles.}
\label{fig:recurrence}
\end{figure*}
We first removed item-level subword count and activation norms, then asked how much of the distance between languages came from ancestry, contact, script, and subwords, and how much model families share past them (Figure~\ref{fig:recurrence}a,b; Table~\ref{tab:s_unit_metric}). Those controls explain about a fifth of the variance of the distances (\ModOneStageTwoBaseMinPct{}\% to \ModOneStageTwoBaseMaxPct{}\%) and absorb much of the raw survey match. Adding the other four families roughly triples explained variance (\ModOneLofoTotalMinPct{}\% to \ModOneLofoTotalMaxPct{}\%), well past \texttt{WALS} and \texttt{CLICS\textsuperscript{3}}, so families share far more than these factors explain.

All family-averaged inter-family comparisons were positive, and under $\CKAdeb$ \ViewA{} beat \ViewB{} (Table~\ref{tab:s_unit_metric}). When we averaged over all of the layers, cross-family \ViewA{} agreement was high relative to the five-fold ceiling, and excluding Indo-European languages still left strong convergence, so shared \ViewA{} meaning goes past Indo-European vocabulary.

We next asked if those shared distances follow how languages reuse words and build clauses (Figures~\ref{fig:recurrence}d, \ref{fig:external_references}b; Tables~\ref{tab:s_typology_60lang}--\ref{tab:s_typology_flores52}). On controlled sequences, \ViewB{} distances tracked \texttt{CLICS\textsuperscript{3}} colexification (gaps filled from close relatives), \texttt{WALS} nominal and clausal syntax, and \texttt{Grambank} word order past the controls, but spoken phonology and bound morphology are near zero, and \ViewA{} points the same way. On natural \texttt{FLORES-200} clauses of \NumFloresLangs{} languages, whole-sentence averages blurred polysemy, but target-word spans from separate sentences recovered directly attested \texttt{CLICS\textsuperscript{3}} links ($\rho = \StepTwoOneSpanClicsRho{}$ against $\StepTwoOneSentClicsRho{}$) and full clauses brought out \texttt{Grambank} core case in every model (Appendices~\ref{app:atlas_references}--\ref{app:scale}), so the maps reflect word meaning and clause grammar.

Next, we checked if languages share local coordinate axes in one model (Figure~\ref{fig:recurrence}c; Table~\ref{tab:s_coordinate_recovery}). Copying activations from another language gives negative recovery in every model due to shifted, rotated axes. Centering and scaling turns recovery positive, and out-of-fold orthogonal alignment lifts recovery further and is higher than the random subsets in all of the models. Random subsets still keep nearly all of the \ViewA{} agreement between model families (Figure~\ref{fig:external_references}c), in line with the Johnson--Lindenstrauss lemma (\citeyear{johnson1984extensions}) that a random projection of a wide layer nearly preserves distances between points. We therefore ran causal edits to separate active circuits from such subsets.

\begin{figure*}[t]
\centering
\includegraphics[width=\textwidth]{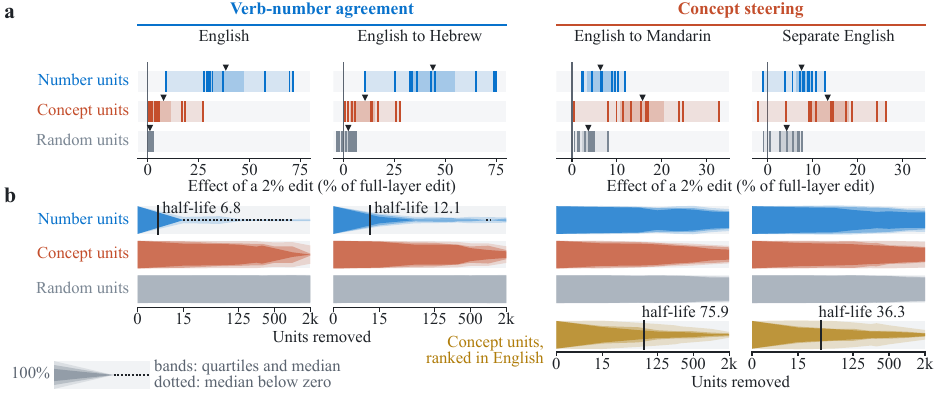}
\caption{A few units carry verb agreement, and \ViewA{} steering spreads over many. \textbf{a},~Effect of editing a few hundred number (blue), \ViewA{} (coral), or random (grey) units (\% of full edit) on English and Hebrew agreement, next to Mandarin and out-of-fold English (\emph{Separate English}) \ViewA{} steering, with model ticks, mean triangles, and range bands on separate scales. \textbf{b},~Effect left as top units are removed (linear to 15, then log), with medians (dotted below zero), quartile bands, half-life ticks, and \ViewA{} ranked in other languages (coral) or English (ochre).}
\label{fig:english_causal}
\end{figure*}

\subsection{\texorpdfstring{\ViewA{}}{Concept} Steering Uses Many Units and Verb Number Few}
\label{sec:causal_results}
Because random subsets keep passive distances, we fitted one middle-layer direction on two noun classes and tested it on the third (Table~\ref{tab:s_english_primary}). In every model, the subject edit weakened the right verb (mean \ModTwoEnAMean{} nats), far more than orthogonal or earlier-word controls (Appendix~\ref{app:causal_estimands}). Weakening zero-plural \emph{these sheep} with a vector from inflected nouns points toward abstract number, and a counter-edit at \emph{clearly} restored part of the agreement in seven models.

Unrescaled \SubspacePctWidth{}\% projections ($\DeltaSuff(\mathcal{U})$) next tested if agreement and \ViewA{} meaning share the same units (Figure~\ref{fig:english_causal}a; Table~\ref{tab:s_double_dissociation}). Random subsets fall near zero. Here $\hat{U}_{\mathrm{num}}$ keeps about two fifths of the English and Hebrew agreement edits (\ModTwoEnSvaUnumPct{}\% and \ModTwoHeSvaUnumPct{}\%), well above $\hat{U}_{\mathrm{con}}$ and random sets. On English-to-Mandarin \ViewA{} steering, $\hat{U}_{\mathrm{con}}$ keeps about a sixth of the full edit (\ModTwoZhConUconPct{}\%), well above $\hat{U}_{\mathrm{num}}$ and random sets, so agreement and word meaning lean on different units.

We then ran graded ablations to check if \ViewA{} steering spreads over redundant units (Figures~\ref{fig:english_causal}b, \ref{fig:s_knockout_invariance}). Removing fewer than fifteen top units halved the number edit in most of the models in English and Hebrew. After \NumKnockoutMaxK{} units were removed, \ViewA{} steering ranked in other languages still kept roughly half of its effect in the median model in Mandarin and English. When units were ranked by English output norm in both tasks, Mandarin steering took about six times as many units to halve as Hebrew number at the median (Appendix~\ref{app:unit_confined}), so models spread \ViewA{} meaning widely but keep verb number compact.

\subsection{Grammar Edits Transfer Across Languages That Mark the Feature}
\label{sec:transport_results}
\begin{figure*}[t]
\centering
\includegraphics[width=\textwidth]{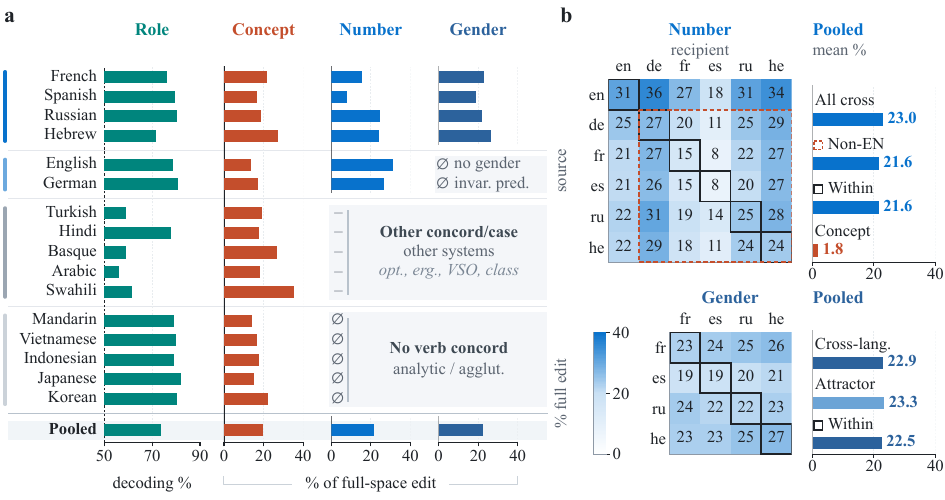}
\caption{Number and gender edits transfer between languages that mark them, and roles decode in all tested languages. \textbf{a},~Role decoding (teal) beats chance and verb-phrase edits (coral) beat random sets in all tested languages, next to verb number (blue) and inanimate gender (navy) with absent ($\varnothing$) and other concord (dash) systems marked. \textbf{b},~Directed number ($\hat{U}_{\mathrm{num}}$) and gender ($\hat{U}_{\mathrm{gen}}$) transfers (\% of full edit), with solid boxes for self-transfers, a dashed box for non-English transfers, pooled means at right, and a light-blue attractor bar.}
\label{fig:transport_profile}
\end{figure*}
We next tested if grammar circuits copy English or follow the features of each language along Greenberg's hierarchy in \NumFunnelLangs{} languages (Figure~\ref{fig:transport_profile}; Appendix~\ref{app:causal}; Tables~\ref{tab:s_hierarchy_16lang_causal}--\ref{tab:s_gender_4x4}). Probes trained on the other languages decode agent against patient roles above chance in every language (mean \StepTwoThreeRoleProbeAcc{}\%), from Mandarin to Swahili \emph{daktari alimponya mgonjwa} and Basque \emph{medikuak gaixoa sendatu zuen}, both `doctor cured patient', where Basque marks the agent with its own ergative case (Table~\ref{tab:s_multiscript_stimuli_part2}). Pooled role edits within languages (including Mandarin) and from English push continuations toward the swapped role above the random sets.

On multi-word verb phrases with fixed inflection, which separate word meaning from fused endings on single-word Hebrew verbs (Figure~\ref{fig:external_references}c; Appendix~\ref{app:hebrew_transport}), \ViewA{} units beat random sets in every language and exceed number units on the pooled average (Table~\ref{tab:s_hierarchy_16lang_causal}).

On nominative verb number in English, German, French, Spanish, Russian, and Hebrew (Figure~\ref{fig:transport_profile}b; Table~\ref{tab:s_sva_6lang_allpairs}), every directed transfer beats \ViewA{} and random units through number units, including every transfer outside English (mean \StepTwoThreeSvaNonEnPct{}\% of the full edit; Figure~\ref{fig:s_strength_cue}b), even though strength varies by recipient language. Applied as is, the English number axis also ranks sentences in the five other languages much as their own axes do ($\rho = \ModTwoFiveLangRhoMin{}$ to $\ModTwoFiveLangRhoMax{}$; Figure~\ref{fig:s_strength_cue}a), so both axes affect many of the same items.

We next tested inanimate gender in French, Spanish, Russian, and Hebrew, where predicate adjectives agree with the noun (French \emph{la porte est ouverte} `the door is open', Hebrew \emph{ha-gesher haya patua\d{h}} `the bridge was open'; Table~\ref{tab:s_multiscript_stimuli_part2}). All of the gender transfers (Figure~\ref{fig:transport_profile}b; Table~\ref{tab:s_gender_4x4}) worked on full and attractor frames, and pooled $\hat{U}_{\mathrm{gen}}$ beat $\hat{U}_{\mathrm{con}}$ and random sets. Disjoint $\hat{U}_{\mathrm{gen}}$ stays far above disjoint $\hat{U}_{\mathrm{num}}$ after overlap is removed, so models learn separate circuits where those features are marked. We next ask if human cortex favors \ViewA{} over syntax units.

\begin{figure*}[t]
\centering
\includegraphics[width=\textwidth]{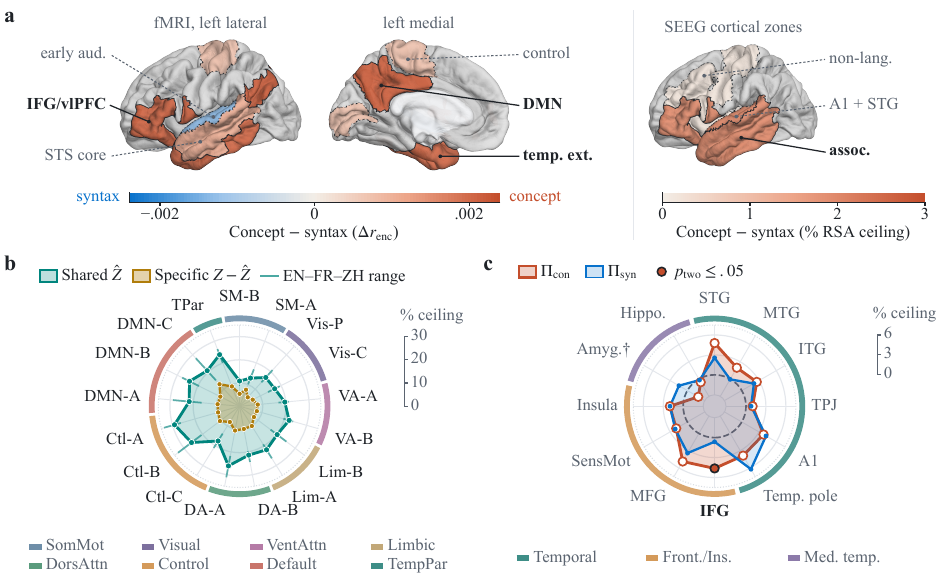}
\caption{Trilingual story fMRI fits the shared state $\hat{Z}$ better than the family-specific rest $Z-\hat{Z}$, and \ViewA{} units fit story and association cortex better than syntax units. \textbf{a},~Hemisphere-pooled advantage of \ViewA{} (coral) over syntax (blue) in story fMRI under shared projection and on the primary SEEG split (solid outlines and bold labels, $p_{\mathrm{two}}\le 0.05$). \textbf{b},~Story fMRI encoding (share of the noise ceiling) across Yeo networks for shared $\hat{Z}$ (teal, whiskers span languages) and family-specific rest $Z-\hat{Z}$ (ochre). \textbf{c},~Mandarin SEEG match with \ViewA{} (coral) and syntax (blue) units chosen in other languages around the dashed zero ring (the filled dot marks uncorrected significance and $^\dagger$ a sparsely sampled area; Tables~\ref{tab:s_wholebrain_fmri_yeo17}, \ref{tab:s_wholebrain_seeg_12anat}).}
\label{fig:brain}
\end{figure*}

\subsection{Human Cortex Tracks Model States Shared Across Families}
\label{sec:brain_results}
Before projecting \ViewA{} and clause-syntax subspaces onto cortex, we checked how much of the raw alignment comes from pacing and subwords. Once length, duration, rate, and subword count are removed out of fold in English, French, and Mandarin \emph{Le Petit Prince} listeners, full-$Z$ encoding drops, but reaches roughly a fifth of the ceiling in each language (\ModThreeFrDpartPctCeil{}\% to \ModThreeEnDpartPctCeil{}\%; Figure~\ref{fig:causal_diagnostics}a; Table~\ref{tab:s_lpp_multilingual_fmri}). Over the atlas parcels with the highest agreement between listeners (inter-subject correlation, ISC), the shared state $\hat{Z}$ keeps over nine tenths of full $Z$ averaged per language and beats the family-specific rest $Z-\hat{Z}$ in every model and language, nearly reaching the full-model fit. Over most of the Yeo networks, $\hat{Z}$ explains at least twice as much of the ceiling as the family-specific rest (up to \WbFmriMaxSharedPct{}\% for $\hat{Z}$ against at most \WbFmriMaxSpecPct{}\% for $Z-\hat{Z}$; Figure~\ref{fig:brain}b; Table~\ref{tab:s_wholebrain_fmri_yeo17}), and among our target networks its share is highest in the language networks (Figure~\ref{fig:s_brain_loc}c).

We next projected disjoint $\Pi_{\mathrm{con}}$ and $\Pi_{\mathrm{syn}}$ sets onto the temporal receptive windows (TRWs) of the cortex to test if story areas favor shared \ViewA{} meaning over clause form. Under shared projection (Figure~\ref{fig:brain}a; Table~\ref{tab:s_fmri_trw_pooled}), extended temporal cortex, IFG, and DMN each favor $\Pi_{\mathrm{con}}$ over $\Pi_{\mathrm{syn}}$ (direct single-model fits keep a weaker advantage in IFG and lean toward syntax in STS core; Table~\ref{tab:s_fmri_trw_pooled} Panel~B). Above early auditory cortex, the shift $\Delta_{\mathrm{TRW}}$ toward \ViewA{} is positive in all language networks under linear encoding (Figure~\ref{fig:s_brain_loc}b) and is replicated in all of them under kernel RSA (Tables~\ref{tab:s_fmri_trw_pooled}--\ref{tab:s_fmri_trw_per_lang}). As integration widens to narrative areas, brain activity aligns more closely with \ViewA{} than with syntax units.

To check if that \ViewA{} lead holds on brief clauses free of story context, we tested one-second Mandarin SEEG (\emph{q\`{\i}ch\={e} gu\v{a}iw\={a}n} `car turns a bend'; Figure~\ref{fig:brain}a,c). Over all layers, \ViewB{} units show that $\hat{Z}$ beats the family-specific rest in speech-selective and perisylvian A1/STG contacts (Table~\ref{tab:s_brain_matrix}). We next picked midpoint units outside Mandarin. On the primary split, those equal-width disjoint \ViewA{} units fit Mandarin association cortex better than the syntax units (\StepTwoFourSeegAssocPct{}\% of ceiling combined; largest in IFG uncorrected; Tables~\ref{tab:s_seeg_subspace_zones}--\ref{tab:s_wholebrain_seeg_12anat}), and the association lead is significant on that split when both bands are combined, positive in each band on its own, and positive in two further random splits (Figure~\ref{fig:causal_diagnostics}b; Appendices~\ref{app:neural_seeg_subspaces}--\ref{app:seeg_splits}).

When we keep the four syllable windows apart on the primary split, that non-Mandarin \ViewA{} advantage extends into perisylvian auditory, speech-selective, and STG contacts, and non-language control contacts are near zero (Tables~\ref{tab:s_seeg_subspace_zones}--\ref{tab:s_wholebrain_seeg_12anat}). So \ViewA{} units chosen entirely in other languages appear to match spoken Mandarin from speech cortex into association areas better than equally many syntax units.

\section{Conclusion}
\label{sec:conclusion}
Because languages pack close meanings into diverse grammars, we tested if separate model families share one layout of \NumLanguages{} languages. These families build similar language maps that go past ancestry, script, and subwords and recover colexification and clausal syntax. Midpoint edits show that \ViewA{} steering spreads over wide sets of units (narrower when ranked in English), but under fifteen units carry half of the number effect of the feed-forward layer in English and Hebrew. Matched sets of a few hundred units shift pooled roles and carry verb number and inanimate gender between languages that mark them. In human cortex, story fMRI in three languages follows the shared state $\hat{Z}$, and within $\hat{Z}$ \ViewA{} units fit narrative areas better than syntax units. \ViewA{} units chosen outside Mandarin show the same advantage in Mandarin association cortex on the primary SEEG split. Spreading shared meaning widely and packing verb agreement into a few units may be how multilingual models reconcile diverse grammars, and that shared meaning could offer a common space for studying how human brains process speech across languages.\looseness=-1

\section*{Limitations}
\label{sec:limitations}
We edited only a middle feed-forward block of left-to-right decoders along a linear direction, so the edits are likely to understate the full circuit of agreement relative to editing the whole network. Shared base weights among some of the Llama and Qwen models also lower the effective independence of the model sample, so tests over models may overstate how certain the results are. Encoder-only and state-space models are still untested and may behave differently.

Our language maps are limited to text-pretrained models and written inventories of typology, so they are likely to understate spoken phonology and prosody relative to speech-trained models. The grammar edits cover binary number and gender agreement and reversible agent--patient clauses with a single source language at a time. Transfer strength varied over language combinations, so averaging over single source languages may understate the causal structure of richer systems with ergative alignment (Basque), noun classes (Swahili), or reflexives that refer across clauses.

For the brain tests, our corpora cover few languages and differ in recording method, stimulus length, and number of listeners, so they may overstate how far the match extends to other languages. When we project onto the state that the other model families share, across-model variance in story fMRI drops below direct fits, so shared projection is likely to overstate how well a single model generalizes to new listeners. Mandarin SEEG records a small group of patients on brief fixed-pace clauses, which is likely to dampen band differences and may raise split noise in small areas.

\section*{Ethical Considerations}
\label{sec:ethics}
De-identified SEEG group summaries are shared from clinical epilepsy monitoring approved by an institutional ethics board with written informed consent, where staff explained the task and risks aloud before recording and payment matched the share of the task finished. Raw clinical recordings, exact electrode coordinates, and patient identifiers are subject to patient-privacy restrictions. The fMRI data are from the public OpenNeuro \texttt{ds003643} (\emph{Le Petit Prince}) release.

\let\oldthebibliography\thebibliography
\renewcommand\thebibliography[1]{\oldthebibliography{#1}\setlength{\itemsep}{0pt}\setlength{\parsep}{0pt}\exhyphenpenalty=1000\emergencystretch=4em}
\bibliography{references}

\clearpage
\appendix
\setlength{\abovecaptionskip}{1.0pt}
\setlength{\belowcaptionskip}{0.0pt}
\setlength{\parskip}{2.5pt plus 1.5pt minus 0.5pt}
\renewcommand{\topfraction}{0.94}
\renewcommand{\bottomfraction}{0.90}
\renewcommand{\textfraction}{0.10}
\renewcommand{\floatpagefraction}{0.78}
\renewcommand{\dbltopfraction}{0.94}
\renewcommand{\dblfloatpagefraction}{0.85}
\setcounter{topnumber}{2}
\setcounter{bottomnumber}{3}
\setcounter{totalnumber}{6}
\setcounter{dbltopnumber}{1}
\setlength{\textfloatsep}{5pt plus 1.5pt minus 1.5pt}
\setlength{\dbltextfloatsep}{6pt plus 1.5pt minus 1.5pt}
\setlength{\floatsep}{5pt plus 1.5pt minus 1.5pt}
\setlength{\dblfloatsep}{6pt plus 1.5pt minus 1.5pt}
\makeatletter
\setlength{\@fptop}{0pt}
\setlength{\@fpsep}{7pt plus 2pt}
\setlength{\@fpbot}{0pt plus 1fil}
\setlength{\@dblfptop}{0pt}
\setlength{\@dblfpsep}{14pt plus 6pt}
\setlength{\@dblfpbot}{0pt plus 1fil}
\makeatother
\setcounter{table}{0}
\renewcommand{\thetable}{S\arabic{table}}
\renewcommand{\theHtable}{S\arabic{table}}
\setcounter{figure}{0}
\renewcommand{\thefigure}{S\arabic{figure}}
\renewcommand{\theHfigure}{S\arabic{figure}}
\setlength{\belowcaptionskip}{4pt}

\section{Cross-Lingual Model Geometry and Language Typology}
\label{app:atlas}

\subsection{Sixty-Language Parallel Corpora}
\label{app:corpora}
\begin{table*}[!p]
\centering
\caption{Sixty languages in the cross-family representational comparison (24 language families, 44 WALS genera). Identifiers preserve source spellings.}
\label{tab:s_languages}
{\footnotesize\setlength{\tabcolsep}{1.0pt}\renewcommand{\arraystretch}{1.46}
\begin{tabular*}{\textwidth}{@{\extracolsep{\fill}}lll@{\hspace{4pt}}lll@{\hspace{4pt}}lll}
\toprule
Language & ISO & Glottocode & Language & ISO & Glottocode & Language & ISO & Glottocode \\
\midrule
Mandarin & \texttt{cmn} & \texttt{mand1415} & Arabic (Egyptian) & \texttt{arz} & \texttt{egyp1253} & Greek (Modern) & \texttt{ell} & \texttt{mode1248} \\
English & \texttt{eng} & \texttt{stan1293} & Cantonese & \texttt{yue} & \texttt{yuec1235} & Armenian (Eastern) & \texttt{hye} & \texttt{nucl1235} \\
Korean & \texttt{kor} & \texttt{kore1280} & Tamil & \texttt{tam} & \texttt{tami1289} & Hebrew (Modern) & \texttt{heb} & \texttt{hebr1245} \\
Japanese & \texttt{jpn} & \texttt{nucl1643} & Yucatec & \texttt{yua} & \texttt{yuca1254} & Kannada & \texttt{kan} & \texttt{nucl1305} \\
Spanish & \texttt{spa} & \texttt{stan1288} & Hausa & \texttt{hau} & \texttt{haus1257} & Zulu & \texttt{zul} & \texttt{zulu1248} \\
French & \texttt{fra} & \texttt{stan1290} & Amharic & \texttt{amh} & \texttt{amha1245} & Igbo & \texttt{ibo} & \texttt{nucl1417} \\
German & \texttt{deu} & \texttt{stan1295} & Somali & \texttt{som} & \texttt{soma1255} & Ewe & \texttt{ewe} & \texttt{ewee1241} \\
Hindi & \texttt{hin} & \texttt{hind1269} & Wolof & \texttt{wol} & \texttt{nucl1347} & Oromo (Harar) & \texttt{hae} & \texttt{east2652} \\
Arabic (Modern Standard) & \texttt{arb} & \texttt{stan1318} & Tagalog & \texttt{tgl} & \texttt{taga1270} & Berber (Middle Atlas) & \texttt{tzm} & \texttt{cent2194} \\
Russian & \texttt{rus} & \texttt{russ1263} & Javanese & \texttt{jav} & \texttt{java1254} & Maltese & \texttt{mlt} & \texttt{malt1254} \\
Portuguese & \texttt{por} & \texttt{port1283} & Maori & \texttt{mri} & \texttt{maor1246} & Nepali & \texttt{npi} & \texttt{nepa1254} \\
Indonesian & \texttt{ind} & \texttt{stin1234} & Khmer & \texttt{khm} & \texttt{cent1989} & Sinhala & \texttt{sin} & \texttt{sinh1246} \\
Turkish & \texttt{tur} & \texttt{nucl1301} & Burmese & \texttt{mya} & \texttt{nucl1310} & Lao & \texttt{lao} & \texttt{laoo1244} \\
Vietnamese & \texttt{vie} & \texttt{viet1252} & Finnish & \texttt{fin} & \texttt{finn1318} & Ukrainian & \texttt{ukr} & \texttt{ukra1253} \\
Thai & \texttt{tha} & \texttt{thai1261} & Hungarian & \texttt{hun} & \texttt{hung1274} & Cherokee & \texttt{chr} & \texttt{cher1273} \\
Swahili & \texttt{swh} & \texttt{swah1253} & Georgian & \texttt{kat} & \texttt{nucl1302} & Fijian & \texttt{fij} & \texttt{fiji1243} \\
Persian & \texttt{pes} & \texttt{west2369} & Guaraní & \texttt{gug} & \texttt{para1311} & Aymara (Central) & \texttt{ayr} & \texttt{cent2142} \\
Basque & \texttt{eus} & \texttt{basq1248} & Navajo & \texttt{nav} & \texttt{nava1243} & Nahuatl (Tetelcingo) & \texttt{nhg} & \texttt{tete1251} \\
Yoruba & \texttt{yor} & \texttt{yoru1245} & Greenlandic (West) & \texttt{kal} & \texttt{kala1399} & Pitjantjatjara & \texttt{pjt} & \texttt{pitj1243} \\
Quechua (Imbabura) & \texttt{qvi} & \texttt{imba1240} & Mapudungun & \texttt{arn} & \texttt{mapu1245} & Dyirbal & \texttt{dbl} & \texttt{dyir1250} \\
\bottomrule
\end{tabular*}}
\end{table*}

In Table~\ref{tab:s_languages}, we list the \NumLanguages{} languages (\NumLangFamilies{} language families, \NumWalsGenera{} WALS genera, and \NumLangPairs{} cross-language comparisons indexed by $\ell,\ell_1,\ell_2\in\mathcal{L}$) tested in the \NumModels{} open-weight models of transformer depth $L$ from \NumFamilies{} model families (Appendix~\ref{app:models}). Distinct from those \NumWalsGenera{} genera, 44 languages are in the \texttt{WALS} 200-language sample \citep{wals2020v4}, and the set covers six macroareas (Eurasia 33 with West Greenlandic, Africa 12, Papunesia 5, North America 4, South America 4, Australia 2). Because 1,623 of the \NumLangPairs{} comparisons (91.7\%) cross family lines and 47 languages (1,081 comparisons) sit outside the 13 Indo-European ones, we ran whole-language node permutations (\NumNodePerms{} draws), non-Indo-European checks, and dyadic controls so significance tests account for relational dependence.

Controlled materials align lexical items into parallel four-word clauses such as ``friend pal treat guest'' and ``car auto turn bend'' (word-for-word glosses of four-syllable Mandarin NP+VP clauses) in \NumSemCategories{} semantic categories (Actions, Animals, Artifacts, Changes, Humans, Natural; 320 occurrences over 40 trials forming 100 unique sequences). In the model analyses, all repetitions of a sequence stay in one fold. Machine-drafted translations in each language were verified independently by two annotators or reference-lexicon verifiers. For generalization beyond four-word clauses, we extract parallel natural sentences from \texttt{FLORES-200} \citep{goyal2022flores,nllb2022nolanguage} in \NumFloresLangs{} languages (\NumFloresScripts{} scripts) and isolate direct lexeme-aligned spans in \NumDirectSpanLangs{} languages (\NumDisjointSpanLangs{} with target-word spans from separate sentences over \NumClicsTopPairs{} \texttt{FLORES}-attested \texttt{CLICS\textsuperscript{3}} colexifications; Table~\ref{tab:s_multiscript_stimuli_part1}).

\subsection{How \texorpdfstring{\ViewA{}}{Concept}, \texorpdfstring{\ViewB{}}{Subspace}, and \texorpdfstring{\ViewC{}}{Rhythm} Are Computed}
\label{app:atlas_readouts}
We built three representational views from the intermediate feed-forward activations $a_u$ in the middle half of the layers ($\lfloor L/4\rfloor$ to $\lfloor 3L/4\rfloor-1$, \SubspacePctWidth{}\% per layer). The \ViewA{} view takes conceptual units $\hat{U}_{\mathrm{con}}$ by six-category effect size on $|a_u|$ and compares clause representational dissimilarity matrix (RDM) vectors ($1-r$, Pearson $r$). For \ViewB{}, we joined $\hat{U}_{\mathrm{con}}$ equally with syntactic units $\hat{U}_{\mathrm{syn}}$ (clauses against word lists) on signed matrices using unbiased Hilbert--Schmidt independence criterion (HSIC, the dependence between two sets of activations) $\CKAdeb$ \citep{kornblith2019cka,song2012feature}, and for \ViewC{} we compared four-position clause mean and SD profiles of $|a_u|$ on the same units. We used five sequence-disjoint folds to separate unit selection from evaluation, and we averaged cross-family Spearman recurrence equally over all \NumFamilyPairs{} inter-family comparisons. We got reliability ceilings from leave-one-family-out bounds and five-fold Spearman--Brown $5\mathrm{Rel}/(1+4\mathrm{Rel})$ \citep{spearman1910correlation} from single-fold $\mathrm{Rel}$; cross-model agreement is divided by the geometric mean of both models' ceilings.

\subsection{Multilingual Decoder Architectures}
\label{app:models}
\begin{table*}[!tbp]
\centering
\caption{Primary 11-model, 5-family multilingual model set (434 total layers), architecture specifications, and uniform 2.00\% FFN unit subsets ($k_{2\%}$). Mid-deep ranges use 0-based inclusive block indices; midpoint interventions apply at block $\lfloor L/2 \rfloor$. Raw $\hat{U}_{\mathrm{con}}$--$\hat{U}_{\mathrm{num}}$ overlap (mean 2.98\%) stays intact in double-dissociation and knockout tests, and cross-lingual hierarchy and cortical tests drop the overlap of the compared sets. Short axis labels (\texttt{Llama-8B}, \texttt{Llama-ZH}, \texttt{DS-Llama}, \texttt{Qwen-7B}, \texttt{Qwen-7B-It}, \texttt{Qwen-14B}, \texttt{Mistral}, \texttt{Gemma-9B}) match the abbreviated rows in order.}
\label{tab:s_models}
{\footnotesize\setlength{\tabcolsep}{3.0pt}\renewcommand{\arraystretch}{1.46}
\begin{tabular*}{\textwidth}{@{\extracolsep{\fill}}lllcrrcrr}
\toprule
Model & Family & Params & $L$ (mid-deep) & Heads (Q/KV) & $d_{\mathrm{model}}$ & $d_{\mathrm{ffn}}$ ($k_{2\%}$) & Midpoint & Raw overlap \\
\midrule
Llama-3-8B & Llama & 8.0B & 32 (8--23) & 32/8 & 4,096 & 14,336 (287) & 16 & 3.55\% \\
Llama-3-ZH-8B &  & 8.0B & 32 (8--23) & 32/8 & 4,096 & 14,336 (287) & 16 & 3.00\% \\
DS-R1-Llama-8B &  & 8.0B & 32 (8--23) & 32/8 & 4,096 & 14,336 (287) & 16 & 3.62\% \\
\addlinespace[2.5pt]
Qwen2.5-7B & Qwen & 7.6B & 28 (7--20) & 28/4 & 3,584 & 18,944 (379) & 14 & 3.22\% \\
Qwen2.5-7B-It &  & 7.6B & 28 (7--20) & 28/4 & 3,584 & 18,944 (379) & 14 & 3.48\% \\
Qwen2.5-14B &  & 14.8B & 48 (12--35) & 40/8 & 5,120 & 13,824 (276) & 24 & 2.46\% \\
Qwen3.8-27B &  & 27.6B & 64 (16--47) & 24/4 (3:1 hybrid) & 5,120 & 17,408 (348) & 32 & 1.32\% \\
\addlinespace[2.5pt]
Mistral-Nemo-12B & Mistral & 12.2B & 40 (10--29) & 32/8 & 5,120 & 14,336 (287) & 20 & 5.23\% \\
\addlinespace[2.5pt]
Gemma-2-9B & Gemma & 9.2B & 42 (10--30) & 16/8 & 3,584 & 14,336 (287) & 21 & 3.55\% \\
Gemma-4-12B &  & 12.2B & 48 (12--35) & 16/8 (hybrid) & 3,840 & 15,360 (307) & 24 & 1.63\% \\
\addlinespace[2.5pt]
GLM-4-9B & GLM & 9.4B & 40 (10--29) & 32/2 & 4,096 & 13,696 (274) & 20 & 1.75\% \\
\midrule
\textbf{Total / Mean} & 5 families & -- & \textbf{434} & -- & -- & -- & -- & \textbf{2.98\%} \\
\bottomrule
\end{tabular*}}
\end{table*}

In Table~\ref{tab:s_models}, we list the \NumModels{} multilingual open-weight autoregressive decoders from \NumFamilies{} families (\NumTotalLayers{} total layers). We included three Llama models (\texttt{Llama-3-8B}, \texttt{Llama-3-ZH-8B}, and \texttt{DS-R1-Llama-8B}; \citealp{grattafiori2024llama3,cui2023efficient,cui2024rethinking,deepseekai2025deepseekr1}), Mistral (\texttt{Mistral-Nemo-12B}; \citealp{mistral2024nemo}), Gemma (\texttt{Gemma-2-9B}, \texttt{Gemma-4-12B}; \citealp{gemmateam2024gemma2,gemmateam2026gemma4}), and GLM (\texttt{GLM-4-9B}; \citealp{glm2024chatglm}). We also tested four Qwen models: \texttt{Qwen2.5-7B}, \texttt{Qwen2.5-7B-It}, \texttt{Qwen2.5-14B} \citep{qwen2024qwen25}, and the dense text backbone of \texttt{Qwen3.8-27B} (extending Qwen3, \citealp{yang2025qwen3}, in the Qwen3.8 series, \citealp{qwen2026qwen38}), which stacks three linear-attention layers (\texttt{GatedDeltaNet}) per full-attention layer like the sparse mixture-of-experts model \texttt{Qwen3.8-Flash-Next} \citep{qiu2026qwen38}.

All \NumModels{} models prefer the right verb in over 92\% of the English items and pass the cross-allomorph decodability test $T$ (singular against plural in a noun class left out of the fit; Table~\ref{tab:s_english_primary}). In Table~\ref{tab:s_models}, we list the \SubspacePctWidth{}\% FFN widths ($k_{2\%}=274$ to $379$ units) and raw $\hat{U}_{\mathrm{con}}$--$\hat{U}_{\mathrm{num}}$ overlaps (mean \ModTwoOverlapPct{}\%, left intact in double dissociation and knockouts; hierarchy and cortical tests drop the overlap of the compared sets). Every model uses its base tokenizer.

\subsection{Linguistic Databases and Control Variables}
\label{app:atlas_references}
\begin{figure*}[!tbp]
\centering
\includegraphics[width=\textwidth]{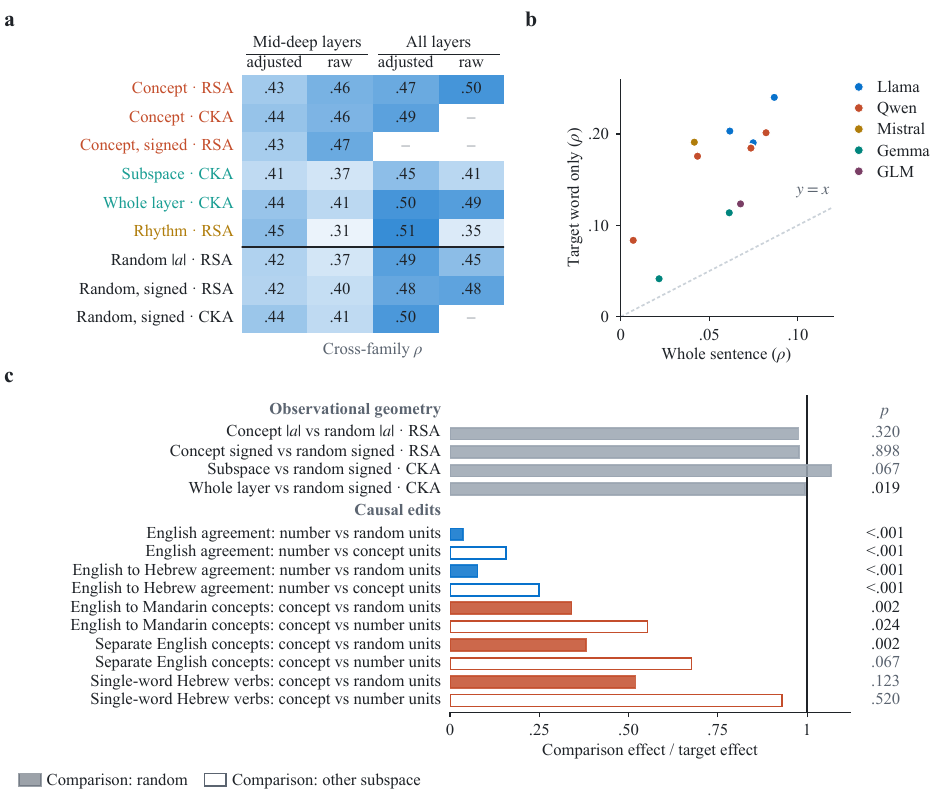}
\caption{Distances between languages still track colexification after the controls, and random sets reproduce unedited distances almost as well. \textbf{a},~Cross-family Spearman rank correlation $\rho$ (five folds, \NumLanguages{} languages) by view, metric, depth, and covariate removal (dashes mark skipped sweeps). \textbf{b},~Per-model \texttt{CLICS\textsuperscript{3}} correlation is higher for target-word spans than for whole sentences in every model (above $y=x$), colored by model family. \textbf{c},~Control-to-target ratios around parity ($1$) for unedited distances (grey), agreement (blue), and \ViewA{} or single-word Hebrew verb edits (coral), with filled random bars, open cross-task bars, and Wilcoxon $p_{\mathrm{two}}$ at right.}
\label{fig:external_references}
\end{figure*}
Four external linguistic references were used: \texttt{WALS v2020.4} (\NumWalsValidPairs{} valid dyads; \citealp{wals2020v4}), \texttt{Glottolog 5.3} trees \citep{glottolog2026}, \texttt{Grambank v1.0.3} \citep{skirgard2023grambank,grambank2023v103}, and \texttt{CLICS\textsuperscript{3}} lexical colexification (\NumClicsLangs{} languages, \NumClicsValidPairs{} dyads; \citealp{rzymski2020clics3,list2016concepticon}). Inside \texttt{CLICS\textsuperscript{3}}, \NumClicsStrictLangs{} languages have a direct Glottocode, dialect descendant, or ISO-639-3 match before any clade imputation (values borrowed from a related branch of the family tree). Sixteen unattested languages take the vector of their nearest attested \texttt{Glottolog} parent or sister clade (which can keep phylogenetic covariance after tree control), and Cherokee is unattested.

On \texttt{FLORES-200}, we read whole decoder-block states from the middle half of the layers, averaged over each clause, taken at its final token, or averaged over the tokens of each target word.

We skipped clade imputation on \texttt{FLORES-200} spans in Figure~\ref{fig:external_references}b by testing the \NumDisjointSpanLangs{} directly attested languages with separate-sentence target-word spans over \NumClicsTopPairs{} colexifications, and every model showed positive colexification alignment (mean $\rho=\StepTwoOneSpanClicsRho{}$; Table~\ref{tab:s_typology_flores52}). In every dyadic regression, we projected out \NumConfounds{} covariates in one orthogonal (QR) regression (\texttt{Glottolog} path length, geographic distance, difference in scripts by Jensen--Shannon divergence, primary script, character trigrams, \texttt{WALS} coverage, subword-type and frequency overlap, subwords per word, unknown-token rate, character length, and midpoint FFN $\log\|\cdot\|_2$ norm). We then ran \NumNodePerms{} whole-language node permutations ($p_{\mathrm{two}}$).

\subsection{Model Families Share Language Maps}
\label{app:atlas_controls}
\label{app:atlas_complete}
\begin{table*}[!tbp]
\centering
\caption{Cross-family convergence and adjusted-$R^2$ variance partitioning across the 11 multilingual models (5 model families) after item-level subwords-per-word and norm residualization. Panel A: per-fold and five-fold RSA and debiased CKA with Spearman--Brown ceiling normalization (Random $|a|$: matched 2.0\% uniform random sets evaluated on $|a|$). Panel B: nested variance partitioning across the three covariate-adjusted mid-deep views (genealogy plus geography, all 12 base controls, incremental typology and \texttt{CLICS\textsuperscript{3}} $\Delta R^2_{\mathrm{adj}}$, leave-one-family-out shared total and excess above controls) with five-fold Spearman--Brown (SB5) ceilings and maximum ceiling ratios (every model stays within both ceilings).}
\label{tab:s_unit_metric}
{\footnotesize\setlength{\tabcolsep}{3.0pt}\renewcommand{\arraystretch}{1.12}
\begin{tabular*}{\textwidth}{@{\extracolsep{\fill}}lllrrrrr}
\toprule
\multicolumn{8}{@{}l}{\textbf{Panel A: Cross-family distance convergence by representational view (60 languages)}} \\
\midrule
Depth & View & Metric & Per-fold $\rho$ & 5-fold $\rho$ & Inter-model / ceil & Family-cons.\ / ceil & Non-IE $\rho$ \\
\midrule
Mid-deep & \textbf{Concept} & RSA & \textbf{0.368} & \textbf{0.430} & \textbf{0.590} & \textbf{0.689} & \textbf{0.409} \\
 & \textbf{Concept} & CKA & \textbf{0.376} & \textbf{0.440} & \textbf{0.571} & \textbf{0.666} & \textbf{0.411} \\
 & Subspace & CKA & 0.361 & 0.408 & 0.468 & 0.557 & 0.373 \\
 & Rhythm & RSA & 0.289 & 0.448 & 0.649 & 0.730 & 0.455 \\
 & Random ($|a|$) & RSA & 0.360 & 0.419 & 0.534 & 0.623 & 0.432 \\
\midrule
All layers & \textbf{Concept} & RSA & \textbf{0.407} & \textbf{0.473} & \textbf{0.740} & \textbf{0.850} & \textbf{0.485} \\
 & \textbf{Concept} & CKA & \textbf{0.420} & \textbf{0.485} & \textbf{0.685} & \textbf{0.785} & \textbf{0.490} \\
 & Subspace & CKA & 0.399 & 0.447 & 0.535 & 0.633 & 0.440 \\
 & Rhythm & RSA & 0.358 & 0.513 & 0.719 & 0.800 & 0.516 \\
 & Random ($|a|$) & RSA & 0.416 & 0.487 & 0.674 & 0.762 & 0.524 \\
\bottomrule
\end{tabular*}
\par\vspace{8pt}\noindent
{\setlength{\tabcolsep}{1.1pt}%
\begin{tabular*}{\textwidth}{@{\extracolsep{\fill}}lrrrrrrrr}
\toprule
\multicolumn{9}{@{}l}{\makebox[0pt][l]{\textbf{Panel B: Nested adjusted-$R^2$ variance partitioning of cross-lingual distances (11-model means)}}} \\
\midrule
View & Gen.+Geo. & 12 ctrl & $+\,$Typ. & Cons.\ tot. & Cons.\ exc. & SB5 ceil & Max tot. & Max exc. \\
\midrule
\emph{Concept} (mid-deep RSA) & 7.2\% & 20.3\% & +2.4\% & \textbf{63.6\%} & \textbf{+43.3\%} & 0.720 & 56.3\% & 11.9\% \\
\emph{Subspace} (mid-deep CKA) & 8.1\% & 20.0\% & +3.2\% & \textbf{64.9\%} & \textbf{+44.9\%} & 0.838 & 63.3\% & 20.0\% \\
Whole-layer (mid-deep CKA) & 9.5\% & 22.8\% & +3.0\% & \textbf{67.4\%} & \textbf{+44.6\%} & 0.830 & 72.5\% & 27.9\% \\
\bottomrule
\end{tabular*}}}
\end{table*}

Because typology co-evolves with ancestry, geography, and script, we partitioned adjusted variance across all \NumModels{} models on the \NumLanguages{}-language matrix in Table~\ref{tab:s_unit_metric} Panel B. All \NumConfounds{} base covariates of genealogy, contact, script, and subwords take \ModOneStageTwoBaseMinPct{}\% to \ModOneStageTwoBaseMaxPct{}\% of adjusted variance and absorb much of the overlap with linguistic surveys. Adding \texttt{WALS} and \texttt{CLICS\textsuperscript{3}} adds only a small increment, versus \ModOneLofoTotalMinPct{}\% to \ModOneLofoTotalMaxPct{}\% total (\ModOneLofoExcessMinPct{}\% to \ModOneLofoExcessMaxPct{}\% above controls) for the other four model families.

In Table~\ref{tab:s_unit_metric} Panel A and Figure~\ref{fig:external_references}a, we report out-of-fold convergence after regressing out item-level subword counts and activation norms. On single folds, \ViewA{} was higher than \ViewB{} and \ViewC{}, though \ViewC{} passes \ViewA{} once five folds are pooled, and over all \NumTotalLayers{} layers family-averaged \ViewA{} agreement reached \ModOneAllLayerFamCeilPct{}\% of the five-fold ceiling (mid-deep, each model is under both reliability ceilings), and agreement between single models stayed at $\rho=\ModOneNonIeAllLayerRho$ after dropping Indo-European languages.

\subsection{Natural Clauses Recover Core Case}
\label{app:scale}
\begin{table*}[!tbp]
\centering
\caption{External lexical and typological regressions on controlled 60-language sequences (mid-deep \emph{Subspace} CKA after 12-covariate QR residualization; 10,000 node permutations, $p_{\mathrm{two}}$; reporting 11-model mean single-model slope $\bar\beta$ and consensus-matrix slope $\beta_{\mathrm{cons}}$). Significant consensus slopes ($p_{\mathrm{two}}\le 0.05$) are in bold; controls for morphological fusion and spoken phonology sit below the rule.}
\label{tab:s_typology_60lang}
{\small\setlength{\tabcolsep}{5.0pt}\renewcommand{\arraystretch}{1.14}
\begin{tabular*}{\textwidth}{@{\extracolsep{\fill}}lrrrr}
\toprule
External linguistic target & Valid dyads & Mean $\bar\beta$ & Consensus $\beta_{\mathrm{cons}}$ & Perm.\ $p_{\mathrm{two}}$ \\
\midrule
WALS nominal syntax (8 features) & 744 & +0.208 & \textbf{+0.277} & $\le 0.0001$ \\
CLICS\textsuperscript{3} weighted Jaccard (59 languages) & 1,643 & +0.103 & \textbf{+0.137} & 0.0389 \\
CLICS\textsuperscript{3} raw colexification rate (59 languages) & 1,643 & +0.094 & +0.126 & 0.0591 \\
CLICS\textsuperscript{3} directly attested (43 languages) & 855 & +0.080 & +0.086 & 0.2645 \\
WALS morphology, verbal, and clausal features & 1,737 & +0.086 & \textbf{+0.102} & 0.0078 \\
WALS all pooled features (188 features) & 1,765 & +0.090 & \textbf{+0.112} & 0.0059 \\
Grambank clausal word order (11 features) & 1,323 & +0.085 & \textbf{+0.120} & 0.0075 \\
\midrule
Grambank morphological fusion (specificity control) & 1,326 & +0.021 & +0.009 & 0.8830 \\
WALS spoken phonology (specificity control) & 1,399 & \ensuremath{-}0.009 & \ensuremath{-}0.022 & 0.7156 \\
\bottomrule
\end{tabular*}}
\end{table*}

\begin{table*}[!tbp]
\centering
\caption{Naturalistic \texttt{FLORES-200} parallel clauses versus controlled four-word sequences under 12-covariate residualization (10,000 node permutations). Top block: matched 52-language clause vs.\ four-word comparison with Wilcoxon $p_{\mathrm{two}}$. Bottom block: additional checks on the 52 \texttt{FLORES-200} languages and on a set of fewer sentences in all 60 languages (significant consensus slopes in bold). Sentences in that set are machine-drafted for the eight languages outside \texttt{FLORES-200} and for Quechua and Oromo, where \texttt{FLORES-200} covers a sister variety. On separate-sentence target-word spans across 150 colexifications (29 attested languages), every model beats whole-sentence averages over 52 languages ($\rho=0.159$ vs.\ $0.056$, within-colexification $\Delta\cos=+0.105$; Figure~\ref{fig:external_references}b).}
\label{tab:s_typology_flores52}
{\footnotesize\setlength{\tabcolsep}{2.2pt}\renewcommand{\arraystretch}{1.12}
\begin{tabular*}{\textwidth}{@{\extracolsep{\fill}}lrrrrrr}
\toprule
 & & \multicolumn{3}{c}{\texttt{FLORES-200} clauses} & \multicolumn{2}{c}{Four-word check} \\
\cmidrule(lr){3-5}\cmidrule(lr){6-7}
External linguistic target & Dyads & Mean $\bar\beta$ & $\beta_{\mathrm{cons}}$ & $p_{\mathrm{two}}$ & 4w $\beta_{\mathrm{cons}}$ & $>$4w $p_{\mathrm{two}}$ \\
\midrule
WALS nominal syntax (8) & 646 & +0.228 & \textbf{+0.286} & $<0.001$ & +0.345 & 0.320 \\
WALS clausal syntax (76) & 1,265 & +0.113 & \textbf{+0.119} & 0.011 & +0.099 & 0.083 \\
Grambank core case GB070 (mean) & 861 & +0.048 & \textbf{+0.060} & 0.027 & +0.017 & $<0.001$ \\
Grambank core case GB070 (final) & 861 & +0.045 & \textbf{+0.054} & 0.045 & +0.017 & 0.003 \\
Grambank word order (11) & 988 & +0.065 & +0.071 & 0.108 & +0.128 & 0.054 \\
WALS spoken phonology (mean) & 1,011 & +0.100 & \textbf{+0.121} & 0.046 & \ensuremath{-}0.063 & $<0.001$ \\
WALS spoken phonology (final) & 1,011 & +0.014 & +0.015 & 0.808 & \ensuremath{-}0.063 & 0.007 \\
\midrule
\multicolumn{7}{@{}l}{\emph{Extended full-clause regressions}} \\
\addlinespace[2pt]
Grambank core case bundle (7, mean) & 860 & +0.027 & +0.032 & 0.263 & -- & -- \\
Grambank locus of marking (34, mean) & 986 & \ensuremath{-}0.015 & \ensuremath{-}0.020 & 0.720 & -- & -- \\
WALS phonology (60-lang., final) & 1,399 & +0.107 & \textbf{+0.133} & 0.008 & -- & -- \\
WALS phonology (52-lang., wRSA final) & 1,011 & +0.119 & \textbf{+0.122} & 0.033 & -- & -- \\
CLICS\textsuperscript{3} weighted Jaccard (52-lang.) & 1,270 & +0.149 & \textbf{+0.178} & 0.008 & -- & -- \\
CLICS\textsuperscript{3} directly attested (52-lang.) & 702 & +0.035 & +0.020 & 0.811 & -- & -- \\
Grambank word order (60-lang., 11) & 1,323 & +0.081 & \textbf{+0.103} & 0.008 & -- & -- \\
\bottomrule
\end{tabular*}}
\end{table*}

Because four-word sequences mostly use citation forms, we next tested \NumFloresLangs{}-language natural \texttt{FLORES-200} clauses (Tables~\ref{tab:s_typology_60lang}--\ref{tab:s_typology_flores52}; Figure~\ref{fig:external_references}b). Over \NumClicsTopPairs{} separate-sentence colexifications, direct lexeme spans beat whole-sentence averages ($\rho=\StepTwoOneSpanClicsRho{}$ against $\StepTwoOneSentClicsRho{}$). After the \NumConfounds{} controls, natural clauses recovered \texttt{WALS} nominal syntax, \texttt{CLICS\textsuperscript{3}} weighted Jaccard overlap, pooled \texttt{WALS} clausal syntax, and binary \texttt{Grambank} core case (\texttt{GB070}, consensus slope $\beta_{\mathrm{cons}}=\StepTwoOneFloresCaseBeta{}$ above four-word $\StepTwoOneDingCaseBeta{}$ in every model; mean slopes $\bar\beta$ in tables), with slopes near zero for coarser case/locus bundles and directly attested \texttt{CLICS\textsuperscript{3}}.

We next checked spoken phonology and random subsets as specificity controls in Tables~\ref{tab:s_typology_60lang}--\ref{tab:s_typology_flores52}. Spoken phonology (\texttt{WALS}) stayed near zero on 60-language four-word clauses and on 52-language clause-final CKA, but whole-clause averages and 60-language clause-final states (ten languages with machine-drafted sentences) kept mild spelling-to-sound covariance, and \texttt{Grambank} bound affixation stayed near zero on controlled sequences. In Figure~\ref{fig:external_references}c, random subsets still kept nearly all passive \ViewA{} agreement (\StepTwoOneJlObsRatioPct{}\%), but control sets fell clearly below target units in edits (English \ViewA{} steering led number units by a smaller margin, and fused single-word Hebrew verbs gave similar target and control effects).

\section{Local Axes Rotate Across Languages}
\label{app:perturbation}
\label{app:decomposition}
\label{app:replacement}
\label{app:local_reconstruction}
\label{app:behavior_scope}
\begin{table*}[!tbp]
\centering
\caption{Out-of-fold cross-lingual local coordinate reconstruction ($1-\mathrm{NMSE}$; units selected on the other 58 languages) per model, progressing from unaligned activation transfer to centering and scaling and out-of-fold orthogonal coordinate alignment (positive and above matched random sets in every model, one-sided Wilcoxon $p_{\mathrm{one}}=0.0005$). Columns report unaligned, standardized (centered and scaled), and orthogonally aligned $1-\mathrm{NMSE}$ ($0$ matches a shuffled target), excess over matched random sets, and gain in Pearson correlation ($r$) with the target coordinates over the shuffled target.}
\label{tab:s_coordinate_recovery}
{\small\setlength{\tabcolsep}{4.0pt}\renewcommand{\arraystretch}{1.12}
\begin{tabular*}{\textwidth}{@{\extracolsep{\fill}}llrrrrr}
\toprule
Model & Family & Unaligned & Standardized & Orthogonal & Excess vs.\ rand & Gain in $r$ \\
\midrule
Llama-3-8B & Llama & \ensuremath{-}5.39 & +0.145 & +0.164 & +0.088 & +0.164 \\
Llama-3-ZH-8B &  & \ensuremath{-}7.97 & +0.126 & +0.147 & +0.080 & +0.149 \\
DS-R1-Llama-8B &  & \ensuremath{-}3.67 & +0.075 & +0.093 & +0.055 & +0.098 \\
\addlinespace[2.5pt]
Qwen2.5-7B & Qwen & \ensuremath{-}2.53 & +0.104 & +0.121 & +0.053 & +0.124 \\
Qwen2.5-7B-It &  & \ensuremath{-}2.09 & +0.097 & +0.111 & +0.055 & +0.113 \\
Qwen2.5-14B &  & \ensuremath{-}1.48 & +0.158 & +0.170 & +0.078 & +0.171 \\
Qwen3.8-27B &  & \ensuremath{-}0.44 & +0.167 & +0.174 & +0.074 & +0.175 \\
\addlinespace[2.5pt]
Mistral-Nemo-12B & Mistral & \ensuremath{-}4.25 & +0.116 & +0.141 & +0.085 & +0.144 \\
\addlinespace[2.5pt]
Gemma-2-9B & Gemma & \ensuremath{-}0.27 & +0.064 & +0.068 & +0.014 & +0.069 \\
Gemma-4-12B &  & \ensuremath{-}0.12 & +0.073 & +0.081 & +0.023 & +0.083 \\
\addlinespace[2.5pt]
GLM-4-9B & GLM & \ensuremath{-}0.87 & +0.168 & +0.182 & +0.089 & +0.180 \\
\midrule
\textbf{Mean $\pm$ SD} & -- & \ensuremath{-}2.64$\pm$2.48 & +0.117$\pm$0.038 & \textbf{+0.132$\pm$0.040} & \textbf{+0.063$\pm$0.026} & +0.134$\pm$0.039 \\
\bottomrule
\end{tabular*}}
\end{table*}

We next tested whether shared distances implied shared local neuron axes on parallel four-word clauses (``car auto turn bend'') in \NumLanguages{} languages (Table~\ref{tab:s_coordinate_recovery}). Scored against a shuffled target ($0$), raw activation copying gave negative recovery ($1-\mathrm{NMSE}=\ModOneProcRawNmse{}$) in every model, and standardizing mean and scale per language turned recovery positive (\ModOneProcCentNmse{}), already above matched random subsets. Out-of-fold orthogonal alignment ($\min_{Q^\top Q=I}[\|XQ-Y\|_F^2 + 15\|Q-I\|_F^2]$ via SVD of $X^\top Y + 15I$ on standardized other-fold clause means $X, Y$ in up to 16 dimensions) with units from the other \NumOofOrthogonalLangs{} languages lifted recovery slightly further to \ModOneProcOrthNmse{}, above matched random subsets in every model.

\section{Causal Subspace Edits Along the Grammatical Hierarchy}
\label{app:causal}

\subsection{One Axis Disrupts English Agreement}
\label{app:causal_estimands}
\label{app:availability}
\label{app:english_fullfit}
\label{app:train_only_causal}
\label{app:english_diagnostics}
\label{app:coupling}
\begin{table*}[!tbp]
\centering
\caption{Out-of-fold English three-class causal intervention (nats) and cross-allomorph linear decodability ($T$, standardized margin) for the 11 multilingual models (leave-one-class-out, exact $2^{12}=4{,}096$ cluster sign-flips, Holm-corrected over three endpoints). Disruption ($A_{\mathrm{att}}$) and specificity ($S_{\mathrm{sel}}$) reach Holm significance in every model ($p_{\mathrm{Holm}}\le 0.00074$ and $\le 0.0079$); adverbial counter-edit rescue ($C_{\mathrm{comp}}$ at \emph{clearly}) varies by architecture.}
\label{tab:s_english_primary}
{\footnotesize\setlength{\tabcolsep}{3.5pt}\renewcommand{\arraystretch}{1.12}
\begin{tabular*}{\textwidth}{@{\extracolsep{\fill}}lrrrrrrrr}
\toprule
 & Decod. & \multicolumn{2}{c}{Disruption} & \multicolumn{3}{c}{Specificity} & \multicolumn{2}{c}{Counter-edit rescue} \\
\cmidrule(lr){2-2}\cmidrule(lr){3-4}\cmidrule(lr){5-7}\cmidrule(lr){8-9}
Model & $T$ & $A_{\mathrm{att}}$ & $p_{\mathrm{Holm}}$ & $S_{\mathrm{sel}}$ & $p_{\mathrm{Holm}}$ & $S_{\mathrm{sel}}/A_{\mathrm{att}}$ & $C_{\mathrm{comp}}$ & $p_{\mathrm{Holm}}$ \\
\midrule
Llama-3-8B & 2.35 & 0.33 & $<0.001$ & 0.31 & $<0.001$ & 0.94 & 0.044 & 0.184 \\
Llama-3-ZH-8B & 2.76 & 0.21 & $<0.001$ & 0.20 & $<0.001$ & 0.94 & 0.026 & 0.005 \\
DS-R1-Llama-8B & 3.01 & 0.33 & $<0.001$ & 0.32 & $<0.001$ & 0.95 & 0.090 & $<0.001$ \\
\addlinespace[2.5pt]
Qwen2.5-7B & 2.89 & 0.20 & $<0.001$ & 0.20 & $<0.001$ & 0.99 & 0.018 & 0.025 \\
Qwen2.5-7B-It & 2.94 & 0.21 & $<0.001$ & 0.21 & $<0.001$ & 0.99 & 0.024 & 0.031 \\
Qwen2.5-14B & 3.54 & 0.10 & $<0.001$ & 0.10 & $<0.001$ & 0.96 & 0.007 & 0.002 \\
Qwen3.8-27B & 2.41 & 0.13 & $<0.001$ & 0.07 & 0.008 & 0.58 & \ensuremath{-}0.006 & 0.933 \\
\addlinespace[2.5pt]
Mistral-Nemo-12B & 2.94 & 0.26 & $<0.001$ & 0.24 & $<0.001$ & 0.95 & 0.010 & 0.093 \\
\addlinespace[2.5pt]
Gemma-2-9B & 2.67 & 0.56 & $<0.001$ & 0.50 & $<0.001$ & 0.90 & 0.028 & 0.002 \\
Gemma-4-12B & 1.82 & 1.86 & $<0.001$ & 1.79 & $<0.001$ & 0.96 & 0.067 & 0.081 \\
\addlinespace[2.5pt]
GLM-4-9B & 2.73 & 0.30 & $<0.001$ & 0.30 & $<0.001$ & 1.00 & 0.049 & $<0.001$ \\
\midrule
\textbf{Mean $\pm$ SD} & 2.73$\pm$0.44 & \textbf{0.41$\pm$0.50} & -- & \textbf{0.39$\pm$0.48} & -- & 0.92$\pm$0.12 & 0.033$\pm$0.028 & -- \\
\textbf{Median} & 2.76 & \textbf{0.26} & -- & \textbf{0.24} & -- & 0.95 & 0.026 & -- \\
\bottomrule
\end{tabular*}}
\end{table*}

For Table~\ref{tab:s_english_primary}, we crossed 36 English subject clusters (regular \emph{pilot/pilots}, irregular \emph{child/children}, zero-plural \emph{this/these sheep}) with 24 frames (864 items, e.g., ``Yesterday$_0$ the$_1$ \emph{child}$_2$ near$_3$ the$_4$ \emph{parents}$_5$ \emph{clearly}$_6$ \emph{appears/appear}''). We found that all \NumModels{} models prefer the right verb in 92.9\% (\texttt{GLM-4-9B}) to 99.9\% (\texttt{Qwen2.5-14B}) of the items before editing and pass cross-allomorph decodability $T$ at $\lfloor L/2\rfloor$.

For each test fold, we fit the axis $v$, edit step $\alpha=0.5\operatorname{median}_i(\Delta h_i^\top v)$, and two banks of \NumOrthDirs{} orthogonal control directions on 24 clusters from two classes. The axis is shrinkage-whitened, so the mean plural--singular difference in each dimension is divided by a variance pulled halfway toward the average variance. We tested the \NumEngClusters{} remaining clusters using exact $2^{12}=\NumEngPerms{}$ one-sided sign-flips, and entered the largest $p$ over the three test classes into Holm correction for three endpoints. Within each noun lexeme, $\langle\cdot\rangle$ averages over sentence frames before we take the per-noun minimum across controls and average $A_{\mathrm{att}}$, $S_{\mathrm{sel}}$, and rescue $C_{\mathrm{comp}}=\min\{R_v, R_v - R_{\mathrm{cmp}}\}$ over the 36 nouns. Here $R_v=\langle(m_{\sigma+b}-m_\sigma)-(m_b-m_0)\rangle$ is scored on singular-subject, plural-attractor frames for subject edit $\sigma$ (opposite the subject's grammatical number) and counter-edit $b$ at \emph{clearly} over perpendicular control $R_{\mathrm{cmp}}$.

Before compiling Table~\ref{tab:s_english_primary}, we checked two architectural controls. Restoring \texttt{Gemma-4-12B} output $\tanh$ softcapping ($\tau_{\mathrm{cap}}=\NumGemmaSoftcap{}$) shrank raw disruption (\GemmaFourSoftcapEnRatio{}$\times$ in English and \GemmaFourSoftcapHeRatio{}$\times$ in Hebrew) but kept each unit set's share nearly intact, and adjacent \texttt{GatedDeltaNet} linear and full-attention blocks in \texttt{Qwen3.8-27B} gave similar local disruption. In Table~\ref{tab:s_english_primary}, $A_{\mathrm{att}}$ and $S_{\mathrm{sel}}$ passed Holm correction in every model, and $C_{\mathrm{comp}}$ passed in seven models.

\subsection{Number Uses Few Units, Meaning Many}
\label{app:unit_confined}
\begin{figure*}[!tbp]
\centering
\includegraphics[width=\textwidth]{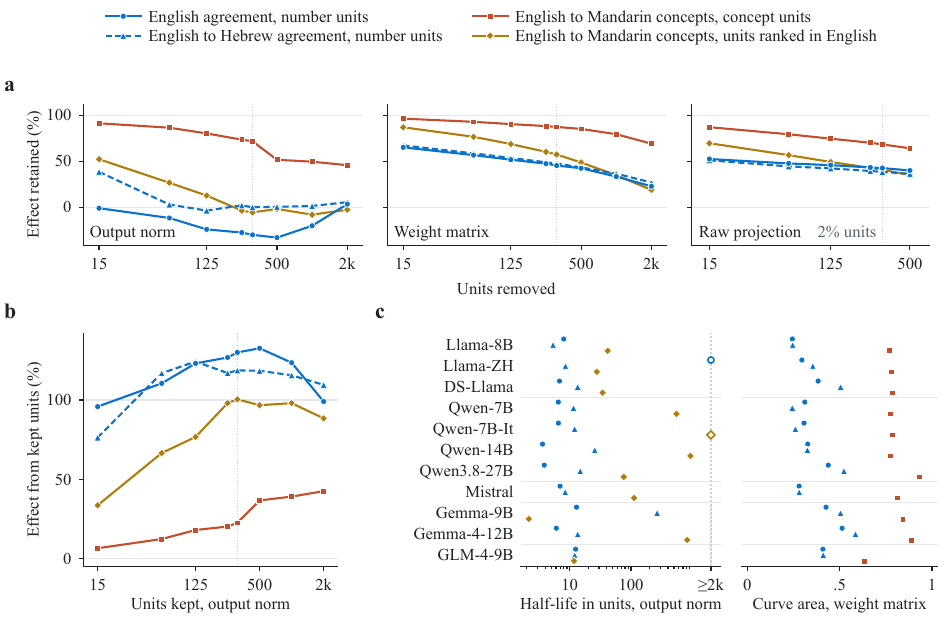}
\caption{A few units carry half of the number edit, and out-of-fold \ViewA{} steering persists over wide unit removal. \textbf{a},~Mean effect kept under output-norm, weight-matrix, and column-space ablations (dotted lines mark the \SubspacePctWidth{}\% set) for English (solid blue) and Hebrew (dashed blue) agreement next to \ViewA{} steering ranked in other languages (coral) or in English (ochre). \textbf{b},~Effect recovered by keeping only the top-$k$ output-norm units. \textbf{c},~Per-model matched half-lives (left, open markers kept over half throughout) and weight-matrix curve areas (right).}
\label{fig:s_knockout_invariance}
\end{figure*}
\begin{table*}[!tbp]
\centering
\caption{Unrescaled 2.0\% subspace double dissociation per model (\% of full-layer edit effect): English and zero-shot Hebrew SVA ($\hat{U}_{\mathrm{num}}$ exceeds $\hat{U}_{\mathrm{con}}$ and matched random controls, two-sided Wilcoxon $p_{\mathrm{two}}<0.001$) versus out-of-fold 53-language English-to-Mandarin conceptual steering ($\hat{U}_{\mathrm{con}}$ exceeds random at $p_{\mathrm{two}}=0.002$ and $\hat{U}_{\mathrm{num}}$ at $p_{\mathrm{two}}=0.024$ in nats). Target-subspace means appear in bold.}
\label{tab:s_double_dissociation}
{\footnotesize\setlength{\tabcolsep}{2.2pt}\renewcommand{\arraystretch}{1.40}
\begin{tabular*}{\textwidth}{@{\extracolsep{\fill}}lrrrrrrrrr}
\toprule
 & \multicolumn{3}{c}{English SVA (\% full)} & \multicolumn{3}{c}{Hebrew SVA (\% full)} & \multicolumn{3}{c}{EN $\to$ ZH concept (\% full)} \\
\cmidrule(lr){2-4}\cmidrule(lr){5-7}\cmidrule(lr){8-10}
Model & $\hat{U}_{\mathrm{num}}$ & $\hat{U}_{\mathrm{con}}$ & Rand & $\hat{U}_{\mathrm{num}}$ & $\hat{U}_{\mathrm{con}}$ & Rand & $\hat{U}_{\mathrm{con}}$ & $\hat{U}_{\mathrm{num}}$ & Rand \\
\midrule
Llama-3-8B & 30.4 & 3.9 & 0.5 & 36.2 & 2.3 & \ensuremath{-}3.0 & 32.7 & 6.5 & 3.7 \\
Llama-3-ZH-8B & 29.8 & 4.8 & 0.6 & 43.3 & 1.0 & \ensuremath{-}2.0 & 23.9 & 6.7 & 1.7 \\
DS-R1-Llama-8B & 31.9 & 3.4 & 0.5 & 43.0 & 13.7 & 6.1 & 24.7 & 9.7 & 4.4 \\
\addlinespace[2.5pt]
Qwen2.5-7B & 71.2 & 18.5 & 2.5 & 73.8 & 16.9 & \ensuremath{-}0.6 & 16.9 & 2.5 & 4.6 \\
Qwen2.5-7B-It & 69.7 & 17.1 & 2.1 & 74.8 & 26.0 & 1.1 & 15.3 & 2.3 & 4.8 \\
Qwen2.5-14B & 36.8 & 27.1 & 0.7 & 45.1 & 27.6 & 6.1 & 13.1 & 4.5 & 2.9 \\
Qwen3.8-27B & 27.7 & 0.8 & 1.1 & 33.8 & 4.3 & 4.6 & 0.5 & 4.4 & 0.6 \\
\addlinespace[2.5pt]
Mistral-Nemo-12B & 57.7 & 5.7 & 0.7 & 65.0 & 13.8 & 3.6 & 8.1 & 2.3 & 4.3 \\
\addlinespace[2.5pt]
Gemma-2-9B & 29.2 & 2.3 & 1.2 & 25.2 & 5.8 & 5.9 & 11.3 & 8.9 & 3.9 \\
Gemma-4-12B & 9.0 & 1.2 & 0.8 & 10.6 & 4.3 & 2.8 & 9.9 & 11.8 & 8.0 \\
\addlinespace[2.5pt]
GLM-4-9B & 29.2 & 0.9 & 1.7 & 32.6 & 0.9 & 1.4 & 16.5 & 10.1 & 1.3 \\
\midrule
\textbf{Mean $\pm$ SD} & \textbf{38.4$\pm$19.4} & 7.8$\pm$8.9 & 1.1$\pm$0.7 & \textbf{43.9$\pm$20.1} & 10.6$\pm$9.7 & 2.4$\pm$3.3 & \textbf{15.7$\pm$8.9} & 6.3$\pm$3.4 & 3.6$\pm$2.1 \\
\bottomrule
\end{tabular*}}
\end{table*}

Because renormalized projection ($v_{\mathcal{U}}=P_{\mathcal{U}} v/\|P_{\mathcal{U}} v\|_2$) scales up off-axis components by $1/\cos\theta$ (for angle $\theta$ between $v$ and the span), we used unrescaled \SubspacePctWidth{}\% projection ($\DeltaSuff(\mathcal{U})=\alpha Q_{\mathcal{U}} Q_{\mathcal{U}}^\top v$) in Table~\ref{tab:s_double_dissociation}. On English and zero-shot Hebrew SVA, matched random sets dropped near zero, as compared to \ModTwoEnSvaUnumPct{}\% and \ModTwoHeSvaUnumPct{}\% for $\hat{U}_{\mathrm{num}}$ (well above $\hat{U}_{\mathrm{con}}$). On out-of-fold \NumOofConceptLangs{}-language English-to-Mandarin steering (English animate--inanimate category-contrast axes at full median step, scored by per-token predicate log-probability drops), $\hat{U}_{\mathrm{con}}$ flipped that ranking (\ModTwoZhConUconPct{}\%), and out-of-fold English conceptual steering beat random controls with a marginal edge over $\hat{U}_{\mathrm{num}}$ ($p_{\mathrm{two}}\ModTwoEnConVsUnumP$; Figure~\ref{fig:external_references}c).

We next ran graded knockouts from $k=15$ to $k=\NumKnockoutMaxK{}$ comparing output-norm ($|\Delta a_u|\|w_u\|_2$, shift $\Delta a_u$ and down-projection column $w_u$), weight-matrix, raw column-space ($k\le 500$), and Top-$k$ sufficiency regimes (Figure~\ref{fig:s_knockout_invariance}), with both $\DeltaKo$ terms scaled to $\|\Delta h_{\mathrm{full}}\|_2=\alpha$. Output-norm retention can fall below 0\% when top units pass 100\% of the net edit. Under output-norm ranking, agreement lost half its effect below $k=15$ in ten of eleven models in English and nine in Hebrew (all but \texttt{Llama-3-ZH-8B} in English, and all but \texttt{Qwen2.5-14B} and \texttt{Gemma-2-9B} in Hebrew). Under weight-matrix ablation at $k=\NumKnockoutMaxK{}$, out-of-fold Mandarin concept steering kept over half of its effect. Under matched English output-norm ranking, Mandarin concepts still needed more units to halve than Hebrew number did ($\StepTwoTwoXlingMatchedMedKcon$ over $\StepTwoTwoXlingMatchedMedKnum$ units; within English, the curve area favored concepts too).

\subsection{Role Decoding and VP Edits Work in Every Language}
\label{app:hebrew_native}
\label{app:hebrew_transport}
\begin{table*}[!tbp]
\centering
\caption{Clause-level thematic-role interventions and inflection-matched multi-token verb-phrase (VP) controls in 16 languages (11-model averages; effects in nats except role-probe accuracy; bold values mark $p_{\mathrm{two}}\le 0.05$). Role probes use leave-one-language-out training over 15 languages; within-language role steering uses five-fold cross-validation ($\ell\to\ell$); VP steering contrasts $\hat{U}_{\mathrm{con}}$ against $\hat{U}_{\mathrm{num}}$ (pooled over 16 languages $p_{\mathrm{two}}=0.019$; pooled over the ten languages outside the SVA test $p_{\mathrm{two}}=0.083$; individual $p_{\mathrm{two}}\le 0.05$ in German, Russian, and Hebrew).}
\label{tab:s_hierarchy_16lang_causal}
{\footnotesize\setlength{\tabcolsep}{2.8pt}\renewcommand{\arraystretch}{1.32}
\begin{tabular*}{\textwidth}{@{\extracolsep{\fill}}llrrrrrrrr}
\toprule
 & & Role probe & \multicolumn{2}{c}{Native $\hat{U}_{\mathrm{role}}$} & \multicolumn{2}{c}{$\mathrm{EN}\to\ell$ $\hat{U}_{\mathrm{role}}$} & \multicolumn{3}{c}{Agreement-matched VP} \\
\cmidrule(lr){3-3}\cmidrule(lr){4-5}\cmidrule(lr){6-7}\cmidrule(lr){8-10}
Typological group & Language & Acc. & Nats & $p_{\mathrm{two}}$ & Nats & $p_{\mathrm{two}}$ & $\hat{U}_{\mathrm{con}}$ & $\hat{U}_{\mathrm{num}}$ & $p_{\mathrm{two}}$ \\
\midrule
Isolating & Mandarin (zh) & 79.0\% & \textbf{0.013} & 0.032 & 0.004 & 0.240 & 0.176 & 0.118 & 0.102 \\
 & Vietnamese (vi) & 80.0\% & \textbf{0.019} & 0.032 & \textbf{0.019} & 0.007 & 0.062 & 0.052 & 0.413 \\
\addlinespace[2.5pt]
Non-agree.\ Austron. & Indonesian (id) & 79.0\% & 0.005 & 0.175 & 0.012 & 0.083 & 0.102 & 0.087 & 0.206 \\
\addlinespace[2.5pt]
Agglut.\ SOV & Japanese (ja) & 82.1\% & \textbf{0.016} & 0.003 & \textbf{0.014} & 0.007 & 0.097 & 0.068 & 0.147 \\
 & Korean (ko) & 80.3\% & \textbf{0.019} & $<0.001$ & \textbf{0.014} & 0.042 & 0.121 & 0.103 & 0.413 \\
 & Turkish (tr) & 59.0\% & 0.002 & 0.413 & 0.003 & 0.898 & 0.104 & 0.024 & 0.083 \\
\addlinespace[2.5pt]
Ergative / Split & Hindi (hi) & 77.9\% & \textbf{0.023} & 0.002 & \textbf{0.013} & 0.032 & 0.118 & 0.081 & 0.123 \\
 & Basque (eu) & 59.2\% & \textbf{0.005} & 0.019 & 0.005 & 0.147 & 0.083 & 0.101 & 0.700 \\
\addlinespace[2.5pt]
Semitic VSO & Arabic (ar) & 56.1\% & 0.000 & 0.465 & 0.002 & 0.083 & 0.061 & 0.045 & 0.175 \\
\addlinespace[2.5pt]
Bantu class & Swahili (sw) & 61.8\% & 0.003 & 0.577 & 0.001 & 0.465 & 0.027 & 0.027 & 0.638 \\
\addlinespace[2.5pt]
Nominative SVA & English (en) & 78.7\% & \textbf{0.009} & 0.010 & \textbf{0.009} & 0.010 & 0.108 & 0.065 & 0.123 \\
 & German (de) & 80.8\% & \textbf{0.016} & 0.002 & 0.007 & 0.102 & \textbf{0.073} & 0.013 & 0.024 \\
 & French (fr) & 76.1\% & \textbf{0.003} & 0.003 & 0.004 & 0.102 & 0.088 & 0.057 & 0.054 \\
 & Spanish (es) & 79.7\% & \textbf{0.007} & 0.032 & \textbf{0.008} & 0.003 & 0.131 & 0.086 & 0.123 \\
 & Russian (ru) & 80.5\% & \textbf{0.014} & 0.003 & 0.010 & 0.102 & \textbf{0.133} & 0.051 & 0.014 \\
 & Hebrew (he) & 71.7\% & \textbf{0.005} & 0.042 & \textbf{0.010} & 0.002 & \textbf{0.067} & 0.027 & 0.010 \\
\bottomrule
\end{tabular*}}
\end{table*}

\begin{table*}[!tbp]
\centering
\caption{Grammatical feature profiles of the 16 hierarchy languages from WALS v2020.4 (49A morphological case count, where ``None'' denotes zero morphological cases; 100A verbal person-marking alignment; 30A gender count, where English pronominal gender is coded as Three against Grambank GB051 nominal gender 0) and Grambank v1.0.3 (GB070 core case; GB089 S verbal suffix; GB051 sex-based nominal gender; -- denotes uncoded). Descriptive word order notes German as V2/SOV (WALS 81A: No dominant order).}
\label{tab:s_hierarchy_16lang_typology}
{\footnotesize\setlength{\tabcolsep}{3.5pt}\renewcommand{\arraystretch}{1.32}
\begin{tabular*}{\textwidth}{@{\extracolsep{\fill}}lllllccc}
\toprule
 & & \multicolumn{3}{c}{WALS v2020.4} & \multicolumn{3}{c}{Grambank v1.0.3} \\
\cmidrule(lr){3-5}\cmidrule(lr){6-8}
Language & Word order & 49A (Case) & 100A (Align.) & 30A (Gender) & GB070 & GB089 & GB051 \\
\midrule
Mandarin (zh) & SVO & None & Neutral & None & 0 & 0 & 0 \\
Vietnamese (vi) & SVO & None & Neutral & None & 0 & 0 & 0 \\
Indonesian (id) & SVO & None & Accusative & None & -- & -- & -- \\
Japanese (ja) & SOV & 8--9 cases & Neutral & -- & 1 & 0 & 0 \\
Korean (ko) & SOV & 6--7 cases & Neutral & -- & 1 & 0 & 0 \\
\addlinespace[2.5pt]
Turkish (tr) & SOV & 6--7 cases & Accusative & None & 1 & 1 & 0 \\
Hindi (hi) & SOV & -- & Accusative & Two & 1 & 0 & 1 \\
Basque (eu) & SOV & 10 or more cases & Ergative & None & 1 & 0 & 0 \\
Arabic (ar) & VSO & -- & -- & -- & 1 & 1 & 1 \\
Swahili (sw) & SVO & None & Accusative & Five or more & 0 & 0 & 0 \\
\addlinespace[2.5pt]
English (en) & SVO & 2 cases & Accusative & Three & 0 & 1 & 0 \\
German (de) & V2 / SOV & 4 cases & Accusative & Three & -- & -- & -- \\
French (fr) & SVO & None & Accusative & Two & 0 & 1 & 1 \\
Spanish (es) & SVO & None & Accusative & Two & -- & -- & -- \\
Russian (ru) & SVO & 6--7 cases & Accusative & Three & 1 & 1 & 1 \\
Hebrew (he) & SVO & None & Accusative & Two & 0 & 1 & 1 \\
\bottomrule
\end{tabular*}}
\end{table*}

In Tables~\ref{tab:s_hierarchy_16lang_causal}--\ref{tab:s_hierarchy_16lang_typology}, we report role decoding, causal role steering, and multi-token VP steering (whether \emph{the dog near the old village} still prefers \emph{barked loudly at strangers} over \emph{hummed softly all night}) in \NumFunnelLangs{} languages (Figure~\ref{fig:transport_profile}a; examples in Table~\ref{tab:s_multiscript_stimuli_part2}). Role decoding worked across all languages. We found that leave-one-language-out (\NumLoloLangs{}-source) linear role probes averaged \StepTwoThreeRoleProbeAcc{}\% accuracy (every language above chance in the mean over models). Pooled over the \NumFunnelLangs{} languages, within-language five-fold $\hat{U}_{\mathrm{role}}$ edits ($\ell\to\ell$) exceeded random controls.

On within-language role edits, twelve languages reached uncorrected significance (including Mandarin), and six passed Holm correction. Transfer from English held on average over the 15 other languages and was significant on its own (uncorrected) in Vietnamese, Japanese, Korean, Hindi, Spanish, and Hebrew. Since single-word Hebrew verbs fuse root and concord, agreement-matched multi-word verb phrases put $\hat{U}_{\mathrm{con}}$ ahead of $\hat{U}_{\mathrm{num}}$ again in Hebrew (\StepTwoThreeVpHeUcon{} vs.\ \StepTwoThreeVpHeUnum{} nats) and pooled over \NumFunnelLangs{} languages (Table~\ref{tab:s_hierarchy_16lang_causal}).

\subsection{Verb-Number Edits Transfer Directly}
\label{app:sva_transfers}
\begin{table*}[!tbp]
\centering
\caption{Cross-lingual verb-number agreement transfer across six languages (11-model averages). Panel A: English-source zero-shot SVA on six languages ($|W_{\mathrm{down}}^\top v|$ unit selection; English $N_{\mathrm{item}}=432$ joins the singular and plural versions of the 864 sentences in Table~\ref{tab:s_english_primary}; one-sided $p_{\mathrm{one}}$ tests $A_{\mathrm{att}}^{\mathrm{en}}>0$), reporting direction cosine, full-layer disruption ($A_{\mathrm{att}}^{\mathrm{en}}$), item-level susceptibility ranking correlation ($\rho$), and direct 2.0\% retention. Panel B: all-language directed SVA summary across the six languages (output-norm selection, symmetric overlap removal; every directed transfer reaches uncorrected $p_{\mathrm{two}}\le 0.042$ against $\hat{U}_{\mathrm{con}}$ and random controls; final column gives $p_{\mathrm{two}}$ for $\hat{U}_{\mathrm{num}}>\hat{U}_{\mathrm{con}}$).}
\label{tab:s_sva_6lang_allpairs}
{\footnotesize\setlength{\tabcolsep}{3.0pt}\renewcommand{\arraystretch}{1.14}
\begin{tabular*}{\textwidth}{@{\extracolsep{\fill}}lrrrrrrrr}
\toprule
\multicolumn{9}{@{}l}{\textbf{Panel A: English-source zero-shot SVA on six languages}} \\
\midrule
 & & & & & \multicolumn{3}{c}{2.0\% subspace retention} & \multicolumn{1}{c}{} \\
\cmidrule(lr){6-8}
Language & $N_{\mathrm{item}}$ & $\cos$ & $A_{\mathrm{att}}^{\mathrm{en}}$ & Rank $\rho$ & $\hat{U}_{\mathrm{num}}$ & $\hat{U}_{\mathrm{con}}$ & Rand & $p_{\mathrm{one}}$ \\
\midrule
English (en) & 432 & 1.000 & 0.409 & 1.000 & \textbf{38.4\%} & 7.8\% & 1.1\% & $<0.001$ \\
German (de) & 588 & 0.362 & 0.269 & 0.743 & \textbf{43.2\%} & 12.0\% & 3.3\% & $<0.001$ \\
French (fr) & 563 & 0.481 & 0.287 & 0.692 & \textbf{32.9\%} & 7.3\% & 1.9\% & $<0.001$ \\
Spanish (es) & 679 & 0.490 & 0.135 & 0.574 & \textbf{30.2\%} & 6.7\% & 1.8\% & $<0.001$ \\
Russian (ru) & 584 & 0.357 & 0.130 & 0.510 & \textbf{39.4\%} & 10.9\% & 1.2\% & $<0.001$ \\
Hebrew (he) & 415 & 0.370 & 0.179 & 0.703 & \textbf{43.9\%} & 10.6\% & 2.4\% & $<0.001$ \\
\bottomrule
\end{tabular*}
\vspace{8pt}
\begin{tabular*}{\textwidth}{@{\extracolsep{\fill}}lrrrrrr}
\toprule
\multicolumn{7}{@{}l}{\textbf{Panel B: Directed cross-lingual SVA transfer summary across six languages (nats except \% full)}} \\
\midrule
Transfer group & $\cos$ & $\hat{U}_{\mathrm{num}}$ & $\hat{U}_{\mathrm{con}}$ & Rand & \% full & $p_{\mathrm{two}}$ \\
\midrule
All zero-shot SVA transfers (30 directed) & 0.486 & 0.091 & 0.006 & 0.008 & 23.0\% & $<0.001$ \\
\textbf{Non-English $\to$ non-English SVA (20 directed)} & 0.518 & \textbf{0.079} & 0.005 & 0.008 & \textbf{21.6\%} & $<0.001$ \\
All non-English-source SVA (25 directed) & 0.499 & 0.101 & 0.007 & 0.009 & 21.7\% & $<0.001$ \\
Within-language diagonals (6 languages) & 1.000 & 0.081 & 0.007 & 0.007 & 21.6\% & $<0.001$ \\
\bottomrule
\end{tabular*}}
\end{table*}

Over all six nominative verb-number languages (English, German, French, Spanish, Russian, Hebrew; Table~\ref{tab:s_sva_6lang_allpairs}), all \NumSvaCrossPairs{} directed transfers worked via source $\hat{U}_{\mathrm{num}}$ at uncorrected significance, with 28 passing 30-transfer Holm correction. On the \NumSvaNonEnPairs{} non-English transfers, mean recovery was \StepTwoThreeSvaNonEnPct{}\% of the full-layer edit.

\subsection{Gender Edits Transfer Outside English}
\label{app:gender_transfers}
\begin{table*}[!tbp]
\centering
\caption{Non-English arbitrary inanimate gender agreement transfers across French, Spanish, Russian, and Hebrew (11-model averages, nats). Every directed transfer passes 12-transfer Holm correction on overall items against $\hat{U}_{\mathrm{con}}$ and random controls; prepositional-phrase attractor items reach uncorrected $p_{\mathrm{two}}\le 0.033$ in every transfer. The Disjoint column reports $\hat{U}_{\mathrm{gen}}\setminus\hat{U}_{\mathrm{num}}^{\mathrm{EN}}$; final column gives $p_{\mathrm{two}}$ for $\hat{U}_{\mathrm{gen}}>\hat{U}_{\mathrm{con}}$.}
\label{tab:s_gender_4x4}
{\small\setlength{\tabcolsep}{4.5pt}\renewcommand{\arraystretch}{1.14}
\begin{tabular*}{\textwidth}{@{\extracolsep{\fill}}lrrrrrr}
\toprule
Directed transfer & $\cos$ & $\hat{U}_{\mathrm{gen}}$ & $\hat{U}_{\mathrm{con}}$ & $\hat{U}_{\mathrm{num}}^{\mathrm{EN}}$ & Disjoint $\hat{U}_{\mathrm{gen}}$ & $p_{\mathrm{two}}$ \\
\midrule
FR $\to$ ES & 0.612 & \textbf{0.221} & 0.007 & 0.011 & \textbf{0.217} & 0.024 \\
FR $\to$ RU & 0.362 & \textbf{0.368} & 0.012 & 0.026 & \textbf{0.360} & 0.003 \\
FR $\to$ HE & 0.230 & \textbf{0.370} & 0.020 & 0.024 & \textbf{0.363} & 0.002 \\
\addlinespace[2.5pt]
ES $\to$ FR & 0.612 & \textbf{0.120} & 0.004 & 0.010 & \textbf{0.116} & $<0.001$ \\
ES $\to$ RU & 0.328 & \textbf{0.276} & 0.010 & 0.028 & \textbf{0.269} & 0.002 \\
ES $\to$ HE & 0.227 & \textbf{0.323} & 0.017 & 0.032 & \textbf{0.313} & 0.002 \\
\addlinespace[2.5pt]
RU $\to$ FR & 0.362 & \textbf{0.075} & 0.003 & 0.007 & \textbf{0.071} & $<0.001$ \\
RU $\to$ ES & 0.328 & \textbf{0.103} & 0.004 & 0.009 & \textbf{0.097} & $<0.001$ \\
RU $\to$ HE & 0.197 & \textbf{0.191} & 0.014 & 0.026 & \textbf{0.175} & 0.005 \\
\addlinespace[2.5pt]
HE $\to$ FR & 0.230 & \textbf{0.016} & 0.002 & 0.002 & \textbf{0.020} & 0.007 \\
HE $\to$ ES & 0.227 & \textbf{0.022} & 0.002 & 0.003 & \textbf{0.025} & 0.014 \\
HE $\to$ RU & 0.197 & \textbf{0.038} & 0.003 & 0.007 & \textbf{0.043} & 0.003 \\
\bottomrule
\end{tabular*}}
\end{table*}

Because English marks gender on pronouns alone, we next tested predicate-adjective gender (French \emph{ouvert/ouverte} `open') among French, Spanish, Russian, and Hebrew to check features learned outside English (Table~\ref{tab:s_gender_4x4}). All \NumGenderCrossPairs{} directed transfers passed Holm correction overall and worked over prepositional-phrase attractors, and eleven of twelve beat random sets on local single-noun items (uncorrected). Overlap with English number units was small (Jaccard \StepTwoThreeGenNumJaccard{}), and disjoint $\hat{U}_{\mathrm{gen}}\setminus\hat{U}_{\mathrm{num}}^{\mathrm{EN}}$ beat $\hat{U}_{\mathrm{num}}^{\mathrm{EN}}\setminus\hat{U}_{\mathrm{gen}}$ (\StepTwoThreeGenPureUgen{} over \StepTwoThreeGenPureUnum{} nats), so models build separate circuits for marked gender.

\subsection{English Axes Largely Keep Item Ranks}
\label{app:direction_strength}
\label{app:transport_profiles}
\label{app:pp_cue}
\label{app:execution_scope}
\begin{figure*}[!tbp]
\centering
\includegraphics[width=\textwidth]{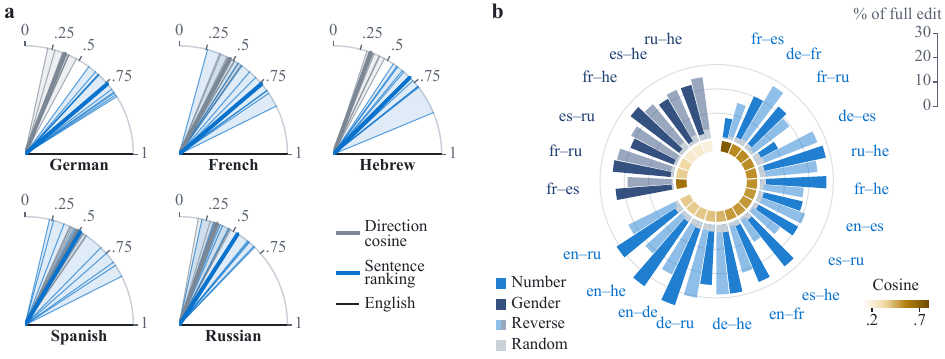}
\caption{Fixed English agreement vectors largely preserve the sentence ranks of other languages even at moderate direction cosines. \textbf{a},~Alignment with English plotted as an arccosine angle from the baseline ($1$) in five languages, where grey rays show direction cosines and blue rays show sentence-ranking correlations for models (thin) and medians (thick). \textbf{b},~Directed transfer (\% of full edit) for verb number (blue) and inanimate gender (navy) ordered clockwise by direction cosine on the inner ring for forward transfer (dark bars), reverse transfer (pale bars), and matched random unit controls (grey inner bases).}
\label{fig:s_strength_cue}
\end{figure*}
We also asked if the English number axis, applied as is, shifts the same sentences as the native axis of each of the five other languages (Table~\ref{tab:s_sva_6lang_allpairs}; Figure~\ref{fig:s_strength_cue}a). On the German, French, and Russian items of \texttt{CLAMS} \citep{mueller2020clams}, its \NumHebrewConfigs{} separate Hebrew configurations, and Spanish items \citep{ferrando2024similarity}, direction cosines were moderate ($\ModTwoFiveLangCosMin{}$ to $\ModTwoFiveLangCosMax{}$), full-layer disruption held in every target, and sentence rankings matched native rankings ($\rho=\ModTwoFiveLangRhoMin{}$ to $\ModTwoFiveLangRhoMax{}$).

\section{Cross-Lingual Human Cortical Alignment}
\label{app:neural}

\subsection{Shared States Match Mandarin Contacts}
\label{app:neural_acquisition}
\label{app:neural_cohort}
\label{app:neural_methods}
\label{app:neural_primary}
\label{app:neural_robustness}
\begin{table*}[!tbp]
\centering
\caption{Kernel RSA between \emph{Subspace} units pooled over all layers and Mandarin clinical SEEG by contact zone (contact counts in parentheses) and frequency band under out-of-fold shared projection ($r_{\mathrm{ceil,low}}$, lower between-patient noise ceiling; RSA gains scaled by $10^3$; one-sided block-permutation $p_{\mathrm{one}}$; bold marks $p_{\mathrm{one}}\le 0.05$, for $\hat{Z}$ testing shared advantage $\eta=\Delta c_{\mathrm{RSA}}(\hat{Z})-\Delta c_{\mathrm{RSA}}(Z-\hat{Z})$).}
\label{tab:s_brain_matrix}
{\footnotesize\setlength{\tabcolsep}{3.0pt}\renewcommand{\arraystretch}{1.12}
\begin{tabular*}{\textwidth}{@{\extracolsep{\fill}}llrrrrrrr}
\toprule
 & & & & \multicolumn{5}{c}{Kernel RSA gain ($\Delta c_{\mathrm{RSA}}\times 10^{3}$)} \\
\cmidrule(lr){5-9}
Cortical zone (contacts) & Frequency band & $n$ & $r_{\mathrm{ceil,low}}$ & Full $Z$ & $p_{\mathrm{one}}(Z)$ & Shared $\hat{Z}$ & $Z-\hat{Z}$ & $p_{\mathrm{one}}(\eta)$ \\
\midrule
Perisylvian auditory (103) & $\le 4$ Hz low-freq. & 13 & 0.200 & +2.31 & 0.138 & +4.70 & +1.18 & 0.060 \\
 & 70--150 Hz high-gamma &  & 0.412 & \textbf{+9.20} & $\le 0.001$ & \textbf{+13.55} & +0.29 & $\le 0.001$ \\
 & Combined bands &  & 0.406 & \textbf{+8.18} & $\le 0.001$ & \textbf{+12.37} & +0.98 & $\le 0.001$ \\
\addlinespace[2.5pt]
Speech-selective (318) & $\le 4$ Hz low-freq. & 21 & 0.283 & +1.52 & 0.089 & +1.93 & +0.55 & 0.149 \\
 & 70--150 Hz high-gamma &  & 0.411 & +1.99 & 0.087 & \textbf{+3.24} & \ensuremath{-}0.98 & 0.017 \\
 & Combined bands &  & 0.447 & \textbf{+2.37} & 0.038 & \textbf{+3.67} & \ensuremath{-}0.20 & 0.015 \\
\addlinespace[2.5pt]
Higher-order assoc.\ (481) & $\le 4$ Hz low-freq. & 21 & 0.290 & \ensuremath{-}0.35 & 0.628 & \ensuremath{-}0.51 & +0.61 & 0.767 \\
 & 70--150 Hz high-gamma &  & 0.389 & +1.10 & 0.193 & +0.76 & \ensuremath{-}0.75 & 0.220 \\
 & Combined bands &  & 0.434 & +0.08 & 0.459 & \ensuremath{-}0.07 & \ensuremath{-}0.37 & 0.425 \\
\addlinespace[2.5pt]
Non-language control (505) & $\le 4$ Hz low-freq. & 20 & 0.282 & \ensuremath{-}2.47 & 0.966 & \ensuremath{-}3.06 & +0.02 & 0.971 \\
 & 70--150 Hz high-gamma &  & 0.435 & \textbf{+2.51} & 0.033 & +3.07 & +0.11 & 0.063 \\
 & Combined bands &  & 0.462 & +0.17 & 0.443 & \ensuremath{-}0.53 & +0.02 & 0.618 \\
\addlinespace[2.5pt]
Whole brain (1,407) & $\le 4$ Hz low-freq. & 21 & 0.373 & +0.04 & 0.471 & +0.38 & +1.06 & 0.675 \\
 & 70--150 Hz high-gamma &  & 0.451 & +1.93 & 0.071 & +2.48 & \ensuremath{-}0.55 & 0.061 \\
 & Combined bands &  & 0.513 & +1.16 & 0.176 & +1.67 & +0.24 & 0.202 \\
\bottomrule
\end{tabular*}}
\end{table*}

For Mandarin SEEG, $N=\NumSeegPatients{}$ clinical epilepsy patients listened to \NumSeegSentences{} isochronous (evenly timed) four-syllable sentences (40 trials, 320 occurrences per person, \NumSeegHz{} Hz, 250 ms/syllable; \citealp{ding2016cortical}; Table~\ref{tab:s_multiscript_stimuli_part2}) under ethics board approval and written consent; raw signals and exact coordinates stay private. The \NumSeegContacts{} contacts (Figures~\ref{fig:brain}a, \ref{fig:s_brain_loc}a) were grouped into five zones: perisylvian auditory, higher-order association, stimulus-blind speech-selective (from training-half repeatability), non-language control, and whole-brain (Table~\ref{tab:s_brain_matrix}; patients need at least two contacts per zone, so zone counts can fall one below the sums over Table~\ref{tab:s_wholebrain_seeg_12anat}).

In Table~\ref{tab:s_brain_matrix}, we list kernel RSA (using the top 1, 2, or 4 model principal components selected with ridge penalties on inner folds) between fixed 1.0 s Mandarin SEEG clauses and \ViewB{} units pooled over all layers (whose selection languages include Mandarin) on two exchanged 20-trial halves against \NumBlockPerms{} trial permutations. We found that shared states aligned selectively in perisylvian high-gamma and speech-selective contacts, and controls had a weak high-gamma signal, so we next tested the same five zones with targeted \ViewA{} and syntax subspaces (Appendix~\ref{app:neural_seeg_subspaces}).

\subsection{Shared States Beat Residuals in fMRI}
\label{app:neural_components}
\label{app:neural_lpp}
\begin{figure*}[!tbp]
\centering
\includegraphics[width=\textwidth]{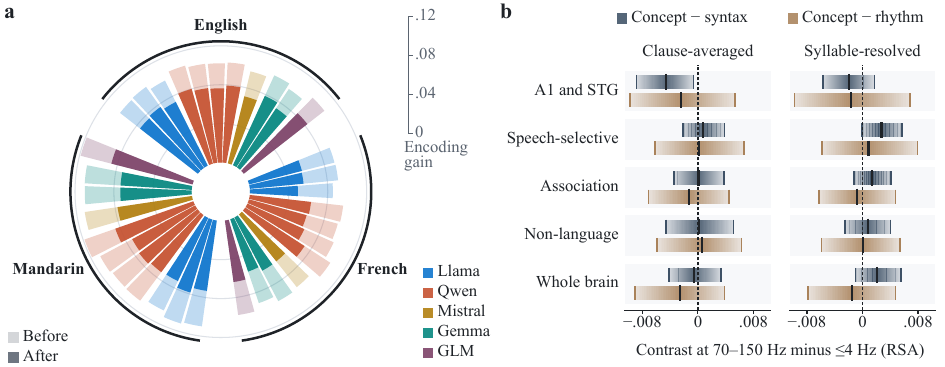}
\caption{Story fMRI encoding stays strong after pacing controls, and the Mandarin association advantage is positive in slow and high-gamma activity. \textbf{a},~Encoding of \emph{Le Petit Prince} ($\ExcessR$ for $Z$, highest-ISC parcels) before (pale) and after (solid) removing length, duration, rate, and subword count, colored by model family. \textbf{b},~High-gamma minus slow-band difference in the Mandarin SEEG advantage of \ViewA{} over syntax (slate) and over \ViewC{} (tan) under clause and syllable timing, with mean ticks and 95\% bootstrap intervals (every zone $p_{\mathrm{two}}>0.1$).}
\label{fig:causal_diagnostics}
\end{figure*}
\begin{table*}[!tbp]
\centering
\caption{\emph{Le Petit Prince} trilingual story-listening fMRI in English, French, and Mandarin ($N=112$ total; top-100 ISC parcels). Panel A: effect of out-of-fold two-sided covariate residualization removing sentence length, audio duration, speech rate, and subword count (five-family equal-weighted means; linear encoding uses the unwhitened rank-16 shared ridge projection). Panel B: per-model covariate-adjusted shared state ($\hat{Z}$, bold) versus family-specific residual ($Z-\hat{Z}$) encoding and single-listener noise-ceiling percentages ($\hat{Z}$ exceeds $Z-\hat{Z}$ in every model and language, one-sided block $p_{\mathrm{one}}\le 0.001$, Wilcoxon $p_{\mathrm{two}}<0.001$ per language).}
\label{tab:s_lpp_multilingual_fmri}
{\footnotesize\setlength{\tabcolsep}{3.0pt}\renewcommand{\arraystretch}{1.12}
\begin{tabular*}{\textwidth}{@{\extracolsep{\fill}}llrrr}
\toprule
\multicolumn{5}{@{}l}{\textbf{Panel A: Effect of out-of-fold two-sided covariate residualization (five-family means)}} \\
\midrule
Language & Metric & Raw & Covariate-adjusted & Reduction \\
\midrule
English ($n=49$) & Linear encoding $\ExcessR$ (full $Z$) & 0.101 & 0.077 & 24.2\% \\
 & Linear encoding $\ExcessR$ (shared $\hat{Z}$) & 0.097 & 0.071 & 27.1\% \\
 & Kernel RSA $\Delta c_{\mathrm{RSA}}$ (shared $\hat{Z}$) & 0.0166 & 0.0086 & 48.4\% \\
\addlinespace[2.5pt]
French ($n=28$) & Linear encoding $\ExcessR$ (full $Z$) & 0.095 & 0.061 & 36.0\% \\
 & Linear encoding $\ExcessR$ (shared $\hat{Z}$) & 0.094 & 0.056 & 40.2\% \\
 & Kernel RSA $\Delta c_{\mathrm{RSA}}$ (shared $\hat{Z}$) & 0.0159 & 0.0057 & 64.5\% \\
\addlinespace[2.5pt]
Mandarin ($n=35$) & Linear encoding $\ExcessR$ (full $Z$) & 0.112 & 0.078 & 30.9\% \\
 & Linear encoding $\ExcessR$ (shared $\hat{Z}$) & 0.111 & 0.075 & 32.2\% \\
 & Kernel RSA $\Delta c_{\mathrm{RSA}}$ (shared $\hat{Z}$) & 0.0278 & 0.0132 & 52.5\% \\
\bottomrule
\end{tabular*}
\vspace{8pt}
\begin{tabular*}{\textwidth}{@{\extracolsep{\fill}}lrrrrrrr}
\toprule
\multicolumn{8}{@{}l}{\makebox[0pt][l]{\textbf{Panel B: Per-model covariate-adjusted shared ($\hat{Z}$) versus family-specific residual ($Z-\hat{Z}$) encoding ($\ExcessR$)}}} \\
\midrule
 & \multicolumn{2}{c}{English} & \multicolumn{2}{c}{French} & \multicolumn{2}{c}{Mandarin} & Full-$Z$ \% ceiling \\
\cmidrule(lr){2-3}\cmidrule(lr){4-5}\cmidrule(lr){6-7}\cmidrule(lr){8-8}
Model & $\hat{Z}$ & $Z-\hat{Z}$ & $\hat{Z}$ & $Z-\hat{Z}$ & $\hat{Z}$ & $Z-\hat{Z}$ & EN / FR / ZH \\
\midrule
Llama-3-8B & \textbf{0.071} & 0.031 & \textbf{0.058} & 0.021 & \textbf{0.076} & 0.022 & 23.2\% / 17.2\% / 20.4\% \\
Llama-3-ZH-8B & \textbf{0.071} & 0.028 & \textbf{0.058} & 0.023 & \textbf{0.076} & 0.026 & 23.6\% / 17.0\% / 21.9\% \\
DS-R1-Llama-8B & \textbf{0.072} & 0.030 & \textbf{0.058} & 0.018 & \textbf{0.075} & 0.024 & 22.5\% / 15.1\% / 20.1\% \\
\addlinespace[2.5pt]
Qwen2.5-7B & \textbf{0.071} & 0.034 & \textbf{0.057} & 0.029 & \textbf{0.076} & 0.022 & 24.5\% / 19.4\% / 20.4\% \\
Qwen2.5-7B-It & \textbf{0.071} & 0.031 & \textbf{0.056} & 0.027 & \textbf{0.075} & 0.026 & 23.7\% / 18.8\% / 21.0\% \\
Qwen2.5-14B & \textbf{0.071} & 0.030 & \textbf{0.057} & 0.028 & \textbf{0.077} & 0.026 & 23.5\% / 19.6\% / 20.5\% \\
Qwen3.8-27B & \textbf{0.070} & 0.033 & \textbf{0.056} & 0.037 & \textbf{0.077} & 0.027 & 24.3\% / 22.2\% / 23.8\% \\
\addlinespace[2.5pt]
Mistral-Nemo-12B & \textbf{0.071} & 0.029 & \textbf{0.055} & 0.026 & \textbf{0.075} & 0.025 & 21.8\% / 18.8\% / 21.6\% \\
\addlinespace[2.5pt]
Gemma-2-9B & \textbf{0.072} & 0.036 & \textbf{0.055} & 0.026 & \textbf{0.074} & 0.030 & 24.1\% / 18.9\% / 20.5\% \\
Gemma-4-12B & \textbf{0.070} & 0.023 & \textbf{0.055} & 0.020 & \textbf{0.075} & 0.028 & 22.4\% / 17.4\% / 20.5\% \\
\addlinespace[2.5pt]
GLM-4-9B & \textbf{0.071} & 0.038 & \textbf{0.057} & 0.025 & \textbf{0.075} & 0.033 & 25.5\% / 19.5\% / 24.1\% \\
\bottomrule
\end{tabular*}}
\end{table*}

\begin{table*}[!tbp]
\centering
\caption{Covariate-adjusted rank-16 cross-family shared ($\hat{Z}$) versus single-family residual ($Z-\hat{Z}$) story fMRI encoding (\% lower inter-listener noise ceiling; $N=112$) across all 17 canonical Yeo networks in eight macro-systems (Figure~\ref{fig:brain}b). Columns give three-language means (bold where conservative one-sided worst-language block $p_{\mathrm{one}}\le 0.05$), EN--FR--ZH language range, residual encoding, conservative one-sided block $p_{\mathrm{one}}(\eta)$, and 11-model Wilcoxon $p_{\mathrm{two}}(\eta)$ for shared advantage $\eta$ ($\hat{Z}$ minus $Z-\hat{Z}$).}
\label{tab:s_wholebrain_fmri_yeo17}
{\footnotesize\setlength{\tabcolsep}{4.0pt}\renewcommand{\arraystretch}{1.20}
\begin{tabular*}{\textwidth}{@{\extracolsep{\fill}}lrrrrrr}
\toprule
 & & \multicolumn{2}{c}{Shared $\hat{Z}$ (\% ceiling)} & Residual & \multicolumn{2}{c}{Shared advantage $\eta$} \\
\cmidrule(lr){3-4}\cmidrule(lr){5-5}\cmidrule(lr){6-7}
Yeo network & Parcels & 3-lang.\ mean & EN--FR--ZH range & $Z-\hat{Z}$ & Block $p_{\mathrm{one}}$ & Model $p_{\mathrm{two}}$ \\
\midrule
Somatomotor B & 81 & \textbf{10.9\%} & 9.0--11.8\% & 5.4\% & 0.005 & $<0.001$ \\
Somatomotor A & 90 & 13.0\% & 10.5--16.7\% & 7.6\% & 0.138 & 0.032 \\
\addlinespace[2.0pt]
Visual Peripheral & 61 & \textbf{16.8\%} & 14.4--20.7\% & 5.2\% & 0.003 & $<0.001$ \\
Visual Central & 73 & \textbf{16.9\%} & 14.1--19.0\% & 6.3\% & 0.044 & 0.003 \\
\addlinespace[2.0pt]
Ventral Attention A & 90 & \textbf{19.6\%} & 17.2--21.0\% & 7.8\% & $\le 0.001$ & $<0.001$ \\
Ventral Attention B & 49 & \textbf{22.2\%} & 20.0--23.6\% & 7.7\% & $\le 0.001$ & $<0.001$ \\
\addlinespace[2.0pt]
Limbic B & 32 & \textbf{20.3\%} & 17.1--24.9\% & 7.7\% & $\le 0.001$ & $<0.001$ \\
Limbic A & 29 & \textbf{22.0\%} & 19.7--26.0\% & 10.0\% & $\le 0.001$ & $<0.001$ \\
\addlinespace[2.0pt]
Dorsal Attention B & 57 & \textbf{21.4\%} & 20.0--24.0\% & 9.9\% & 0.002 & $<0.001$ \\
Dorsal Attention A & 68 & \textbf{26.1\%} & 22.2--30.8\% & 10.6\% & $\le 0.001$ & $<0.001$ \\
\addlinespace[2.0pt]
Control C & 34 & \textbf{17.6\%} & 14.2--20.7\% & 8.0\% & $\le 0.001$ & $<0.001$ \\
Control B & 64 & \textbf{26.0\%} & 21.0--32.8\% & 10.6\% & $\le 0.001$ & $<0.001$ \\
Control A & 59 & \textbf{29.1\%} & 26.7--33.4\% & 9.6\% & $\le 0.001$ & $<0.001$ \\
\addlinespace[2.0pt]
Default Mode A & 82 & \textbf{21.8\%} & 16.8--28.5\% & 9.5\% & $\le 0.001$ & $<0.001$ \\
Default Mode B & 66 & \textbf{24.1\%} & 19.9--27.2\% & 9.3\% & $\le 0.001$ & $<0.001$ \\
Default Mode C & 27 & 20.7\% & 15.5--27.6\% & 12.8\% & 0.099 & 0.005 \\
\addlinespace[2.0pt]
Temporoparietal & 38 & \textbf{23.8\%} & 20.5--26.0\% & 9.2\% & $\le 0.001$ & $<0.001$ \\
\bottomrule
\end{tabular*}}
\end{table*}

\begin{figure*}[!tbp]
\centering
\includegraphics[width=\textwidth]{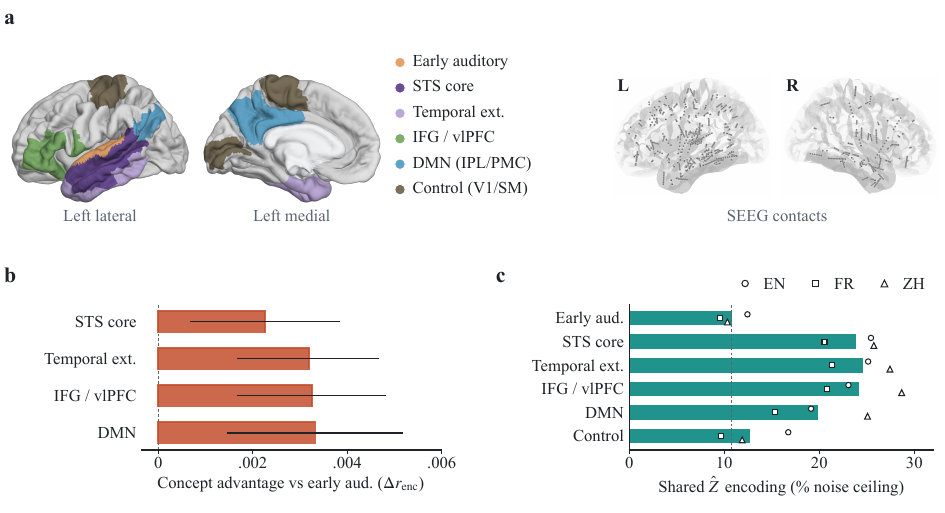}
\caption{Shared $\hat{Z}$ fits language networks about twice as well as early auditory cortex, and in language networks \ViewA{} has an advantage over syntax. \textbf{a},~Left lateral and medial maps of six bilateral fMRI networks plus left and right glass-brain views of Mandarin SEEG contacts. \textbf{b},~Pooled trilingual story fMRI $\Delta_{\mathrm{TRW}}$ (shared $\ExcessR$) plots $\Pi_{\mathrm{con}}-\Pi_{\mathrm{syn}}$ above early auditory cortex (coral bars, 95\% intervals). \textbf{c},~Shared $\hat{Z}$ from the other model families (\% ceiling) plots teal means, EN ($\circ$), FR ($\square$), and ZH ($\triangle$) markers, and the dashed auditory baseline.}
\label{fig:s_brain_loc}
\end{figure*}

We tested all \NumModels{} models on the OpenNeuro \texttt{ds003643} \emph{Le Petit Prince} story fMRI corpus (\citealp{li2022petitprince,zada2025shared}; $N=\NumLppTotal{}$: English $\NumLppEn{}$, French $\NumLppFr{}$, Mandarin $\NumLppCn{}$) in six bilateral Schaefer-\NumSchaeferParcels{} networks \citep{schaefer2018local,yeo2011organization} (389 parcels; Figures~\ref{fig:brain}a, \ref{fig:s_brain_loc}a) plus all \NumYeoNetworks{} Yeo networks.

Odd and even story sections served as cross-validation folds. We used two-sided deconfounding. Out of fold, we regressed sentence length, audio duration, speech rate, and per-model subword count out of both brain and model features before unwhitened rank-16 four-family ridge projection. Unwhitened rank 16 avoids the cancellation of rank-32 whitening on inputs of 32 principal components and keeps eleven distinct model projections in top-\NumTopIscParcels{} ISC parcels, six target networks, and all \NumYeoNetworks{} Yeo networks.

In Table~\ref{tab:s_lpp_multilingual_fmri}, two-sided covariate removal stripped large pacing variance (Panel A), but full-$Z$ encoding still explained roughly a fifth of listener ceilings (\ModThreeFrDpartPctCeil{}\% to \ModThreeEnDpartPctCeil{}\%, Panel B), and $\hat{Z}$ beat $Z-\hat{Z}$ in every model and language.

In Figure~\ref{fig:s_brain_loc}c, ceiling-normalized $\hat{Z}$ encoding peaked in all four language networks above early auditory and control regions. In Table~\ref{tab:s_wholebrain_fmri_yeo17} (Figure~\ref{fig:brain}b), the three-language mean of $\hat{Z}$ took up to \WbFmriMaxSharedPct{}\% of ceiling over all \NumYeoNetworks{} Yeo networks against at most \WbFmriMaxSpecPct{}\% for $Z-\hat{Z}$ (significant under block permutation in all but Somatomotor A and Default Mode C).

\subsection{Story Networks Favor \texorpdfstring{\ViewA{}}{Concept} Units}
\label{app:neural_trw}
\begin{table*}[!tbp]
\centering
\caption{Pooled trilingual story fMRI subspace projection onto cortical temporal receptive windows ($N=112$ listeners in EN, FR, and ZH; all effects scaled by $10^3$). Cross-family shared and per-model direct projections are compared side by side with block-permutation and 11-model Wilcoxon $p_{\mathrm{two}}$ values (bold where both $p_{\mathrm{two}}\le 0.05$). Panel A: network-by-subspace TRW shifts ($\Delta_{\mathrm{TRW}}$ above early auditory cortex) under linear encoding and kernel RSA. Panel B: within-network $\Pi_{\mathrm{con}}-\Pi_{\mathrm{syn}}$ linear encoding contrasts.}
\label{tab:s_fmri_trw_pooled}
{\footnotesize\setlength{\tabcolsep}{3.5pt}\renewcommand{\arraystretch}{1.20}
\begin{tabular*}{\textwidth}{@{\extracolsep{\fill}}llrcrc}
\toprule
\multicolumn{6}{@{}l}{\textbf{Panel A: Network-by-subspace TRW shift ($\Delta_{\mathrm{TRW}}\times 10^{3}$ above early auditory cortex)}} \\
\midrule
 & & \multicolumn{2}{c}{Shared projection} & \multicolumn{2}{c}{Per-model direct} \\
\cmidrule(lr){3-4}\cmidrule(lr){5-6}
Metric & Network contrast & $\Delta_{\mathrm{TRW}}\!\times\!10^{3}$ & Block / Model $p_{\mathrm{two}}$ & $\Delta_{\mathrm{TRW}}\!\times\!10^{3}$ & Block / Model $p_{\mathrm{two}}$ \\
\midrule
Linear encoding & DMN vs.\ early auditory & \textbf{+3.33} & 0.002 / $<0.001$ & \textbf{+3.18} & $\le 0.001$ / $<0.001$ \\
 & IFG vs.\ early auditory & \textbf{+3.26} & 0.002 / $<0.001$ & \textbf{+3.55} & $\le 0.001$ / $<0.001$ \\
 & Extended temporal vs.\ early aud. & \textbf{+3.19} & $\le 0.001$ / $<0.001$ & \textbf{+2.40} & 0.002 / 0.005 \\
 & STS core vs.\ early auditory & \textbf{+2.26} & 0.012 / 0.002 & +1.20 & 0.089 / 0.054 \\
\addlinespace[3pt]
Kernel RSA & DMN vs.\ early auditory & \textbf{+0.49} & $\le 0.001$ / 0.014 & \textbf{+0.34} & $\le 0.001$ / 0.032 \\
 & IFG vs.\ early auditory & \textbf{+0.63} & $\le 0.001$ / 0.002 & +0.19 & 0.034 / 0.083 \\
 & Extended temporal vs.\ early aud. & \textbf{+1.40} & $\le 0.001$ / $<0.001$ & \textbf{+0.84} & $\le 0.001$ / 0.007 \\
 & STS core vs.\ early auditory & \textbf{+1.13} & $\le 0.001$ / $<0.001$ & \textbf{+0.79} & $\le 0.001$ / 0.007 \\
\bottomrule
\end{tabular*}
\vspace{8pt}
\begin{tabular*}{\textwidth}{@{\extracolsep{\fill}}lrcrc}
\toprule
\multicolumn{5}{@{}l}{\textbf{Panel B: Within-network $\Pi_{\mathrm{con}}-\Pi_{\mathrm{syn}}$ linear encoding contrast ($\ExcessR\times 10^{3}$)}} \\
\midrule
 & \multicolumn{2}{c}{Shared projection} & \multicolumn{2}{c}{Per-model direct} \\
\cmidrule(lr){2-3}\cmidrule(lr){4-5}
Cortical network & Contrast $\!\times\!10^{3}$ & Block / Model $p_{\mathrm{two}}$ & Contrast $\!\times\!10^{3}$ & Block / Model $p_{\mathrm{two}}$ \\
\midrule
Early auditory cortex & \ensuremath{-}1.27 & 0.151 / 0.042 & \textbf{\ensuremath{-}2.64} & 0.002 / 0.005 \\
STS semantic core & +0.99 & 0.162 / 0.007 & \ensuremath{-}1.44 & 0.016 / 0.765 \\
Extended lateral temporal & \textbf{+1.92} & $\le 0.001$ / $<0.001$ & \ensuremath{-}0.24 & 0.594 / 0.413 \\
Inferior frontal gyrus (IFG) & \textbf{+1.99} & $\le 0.001$ / $<0.001$ & +0.91 & 0.007 / 0.054 \\
Default-mode network (DMN) & \textbf{+2.06} & $\le 0.001$ / $<0.001$ & +0.54 & 0.236 / 0.278 \\
\bottomrule
\end{tabular*}}
\end{table*}

\begin{table*}[!tbp]
\centering
\caption{Single-language story fMRI sensitivity checks and pooled STS control contrasts under cross-family shared linear encoding ($\Delta_{\mathrm{TRW}}\times 10^{3}$; bold where both block and model $p_{\mathrm{two}}\le 0.05$). STS core is compared with early auditory cortex and primary visual/somatomotor (V1/SM) control; negative values favor the reference.}
\label{tab:s_fmri_trw_per_lang}
{\small\setlength{\tabcolsep}{4.5pt}\renewcommand{\arraystretch}{1.14}
\begin{tabular*}{\textwidth}{@{\extracolsep{\fill}}llrrr}
\toprule
Language / Check & Network contrast & $\Delta_{\mathrm{TRW}}\!\times\!10^{3}$ & Block $p_{\mathrm{two}}$ & Model $p_{\mathrm{two}}$ \\
\midrule
English ($n=49$) & DMN vs.\ early auditory & +1.91 & 0.193 & 0.240 \\
 & IFG vs.\ early auditory & \textbf{+3.37} & 0.006 & $<0.001$ \\
 & STS core vs.\ early auditory & +1.81 & 0.150 & 0.042 \\
\addlinespace[2.5pt]
French ($n=28$) & DMN vs.\ early auditory & \textbf{+4.12} & 0.048 & $<0.001$ \\
 & IFG vs.\ early auditory & \textbf{+5.45} & 0.002 & $<0.001$ \\
 & STS core vs.\ early auditory & +2.55 & 0.122 & $<0.001$ \\
 & STS core vs.\ V1/SM control & \textbf{\ensuremath{-}4.02} & 0.012 & $<0.001$ \\
\addlinespace[2.5pt]
Mandarin ($n=35$) & DMN vs.\ early auditory & \textbf{+4.67} & 0.010 & $<0.001$ \\
 & IFG vs.\ early auditory & +1.34 & 0.445 & 0.413 \\
 & STS core vs.\ early auditory & +2.66 & 0.123 & 0.019 \\
\midrule
Pooled ($N=112$) & STS core vs.\ early aud.\ (unseen listener) & +2.54 & 0.089 & 0.002 \\
 & STS core vs.\ V1/SM control (within-listener) & +0.33 & 0.689 & 0.175 \\
\bottomrule
\end{tabular*}}
\end{table*}

Tables~\ref{tab:s_fmri_trw_pooled}--\ref{tab:s_fmri_trw_per_lang} test disjoint $\Pi_{\mathrm{con}}$ and $\Pi_{\mathrm{syn}}$ sets on story fMRI with four-family shared (unwhitened rank-16 ridge, rank-8 kernel RSA) and direct projection. In each layer, we take the first 128 indexed units selective for any lexical category as the \ViewA{} list. We take the top 128 units selective for sentence/phrase rate or lexical category ranked by language breadth, with unit index breaking ties (EN/FR/ZH for eight models, ZH for \texttt{Qwen3.8-27B}, \texttt{Gemma-4-12B}, and \texttt{GLM-4-9B}), as the combined list. We then drop each list from the other and subsample both to equal width.

Under shared projection, within-network $\Pi_{\mathrm{con}}-\Pi_{\mathrm{syn}}$ was positive in DMN, IFG, and extended temporal cortex, flat in STS core, and slightly syntactic in early auditory cortex (Table~\ref{tab:s_fmri_trw_pooled} Panel B). Above early auditory cortex, linear $\Delta_{\mathrm{TRW}}$ was positive in all four language networks (peaking at $\StepTwoFourTrwDidDmn$ in DMN) and replicated under kernel RSA, which was also positive under direct projection (Panel A).

Three sensitivity checks qualified those contrasts in Tables~\ref{tab:s_fmri_trw_pooled}--\ref{tab:s_fmri_trw_per_lang}. On unseen listeners, the STS core shift above early auditory cortex kept its size with model-level significance alone, and pooled STS core was level with V1/SM control (French controls leaned further toward \ViewA{}). Under direct within-network linear contrasts, IFG favored \ViewA{} at the block level, DMN and extended temporal cortex were near zero, and early auditory cortex and STS core (block level) leaned toward syntax.

\subsection{Non-Mandarin \texorpdfstring{\ViewA{}}{Concept} Fits Mandarin SEEG}
\label{app:neural_seeg_subspaces}
\begin{table*}[!tbp]
\centering
\caption{Mandarin clinical SEEG contrasts using midpoint subspaces selected outside Mandarin (59 languages; integrated $\le 4$ Hz + 70--150 Hz; $N=21$; sites and $n$ in parentheses; bold marks block $p_{\mathrm{two}}\le 0.05$). Panel A: primary 20-vs-20 trial split under linear-kernel RSA (\% between-patient noise ceiling) across matched-feature clause-averaged ($|a_u|$ for $\Pi_{\mathrm{con}}$ and signed $a_u$ for $\Pi_{\mathrm{syn}}$, matching selection; shared and direct), four-syllable time-resolved shared projection, signed activations for both subspaces (direct), and all-layer \ViewA{} versus \ViewB{} RSA (with overlap and native widths kept, Mandarin among selection languages), plus nested cross-validated linear ridge encoding ($\Delta r_{\mathrm{enc}}\times 10^{3}$, which overfits syntactic features and inflates controls). Panel B: stability across three random 20-vs-20 trial splits (on the primary split, the association advantage is positive in both bands; band interactions of the syntax and \ViewC{} contrasts $p_{\mathrm{two}}=0.116$--$0.986$ RSA and $0.086$--$0.996$ ridge; Figure~\ref{fig:causal_diagnostics}b).}
\label{tab:s_seeg_subspace_zones}
{\footnotesize\setlength{\tabcolsep}{1.6pt}\renewcommand{\arraystretch}{1.32}
\begin{tabular*}{\textwidth}{@{\extracolsep{\fill}}lrrrrrr}
\toprule
\multicolumn{7}{@{}l}{\textbf{Panel A: Primary-split SEEG zone contrasts (linear-kernel RSA \% ceiling; ridge $\Delta r_{\mathrm{enc}}\times 10^{3}$; block $p_{\mathrm{two}}$)}} \\
\midrule
 & \multicolumn{5}{c}{Linear-kernel RSA (\% ceiling, block $p_{\mathrm{two}}$)} & Ridge \\
\cmidrule(lr){2-6}\cmidrule(lr){7-7}
Zone (sites, $n$) & Clause Sh. & Clause Dir. & Syllable Sh. & Signed Dir. & All-layer & $\Delta r_{\mathrm{enc}}\!\times\!10^{3}$ \\
\midrule
Perisylvian (103, 13) & +1.86\% (0.162) & +2.00\% (0.058) & \textbf{+2.57\%} (0.036) & +1.83\% (0.056) & \ensuremath{-}0.41\% (0.567) & +3.57 (0.237) \\
Association (481, 21) & \textbf{+1.82\%} (0.040) & \textbf{+1.97\%} (0.005) & \textbf{+2.16\%} (0.004) & \textbf{+1.87\%} (0.004) & \ensuremath{-}0.36\% (0.453) & \textbf{+9.65} (0.004) \\
Speech-sel.\ (318, 21) & +1.36\% (0.123) & +1.17\% (0.083) & \textbf{+1.69\%} (0.027) & +1.21\% (0.052) & \ensuremath{-}0.45\% (0.311) & \textbf{+7.79} (0.006) \\
Whole brain (1,407, 21) & +0.81\% (0.212) & \textbf{+0.94\%} (0.050) & +0.76\% (0.162) & +0.84\% (0.074) & \ensuremath{-}0.35\% (0.294) & \textbf{+7.91} (0.002) \\
Non-lang.\ ctrl (505, 20) & +0.14\% (0.862) & +0.17\% (0.786) & +0.10\% (0.873) & +0.03\% (0.973) & \ensuremath{-}0.27\% (0.524) & \textbf{+6.61} (0.019) \\
\bottomrule
\end{tabular*}
\vspace{8pt}
\begin{tabular*}{\textwidth}{@{\extracolsep{\fill}}lrrrr}
\toprule
\multicolumn{5}{@{}l}{\textbf{Panel B: Stability across three random 20-vs-20 trial splits (clause-averaged RSA \% ceiling, block $p_{\mathrm{two}}$)}} \\
\midrule
Zone \& regime & Split 1 (prim.) & Split 2 & Split 3 & Mean $\pm$ SD \\
\midrule
Association (matched features, shared) & \textbf{+1.82\%} (0.040) & +0.58\% (0.493) & +1.39\% (0.136) & +1.3$\pm$0.6\% \\
Perisylvian aud.\ (matched features, shared) & +1.86\% (0.162) & \ensuremath{-}0.63\% (0.613) & +1.17\% (0.430) & +0.8$\pm$1.3\% \\
Speech-selective (matched features, shared) & +1.36\% (0.123) & \ensuremath{-}0.51\% (0.533) & +1.14\% (0.190) & +0.7$\pm$1.0\% \\
Non-language ctrl (matched features, shared) & +0.14\% (0.862) & \ensuremath{-}0.13\% (0.876) & +0.42\% (0.615) & +0.1$\pm$0.3\% \\
\addlinespace[2.5pt]
Association (signed activations, direct) & \textbf{+1.87\%} (0.004) & \textbf{+1.28\%} (0.028) & +0.88\% (0.137) & +1.3$\pm$0.5\% \\
Association (signed activations, shared) & +1.18\% (0.146) & \textbf{+1.57\%} (0.049) & +1.24\% (0.133) & +1.3$\pm$0.2\% \\
\bottomrule
\end{tabular*}}
\end{table*}

\begin{table*}[!tbp]
\centering
\caption{Non-Mandarin conceptual versus syntactic subspace contrasts across 12 disjoint clinical Mandarin SEEG anatomical structures ($N=21$, clause-averaged linear-kernel RSA \% ceiling; grouped into temporal, frontal/insular, and medial temporal structures; Figure~\ref{fig:brain}c). Columns report patient and contact counts, individual subspace scores, primary-split shared-projection and direct contrasts (uncorrected block $p_{\mathrm{two}}$, bold where $p_{\mathrm{two}}\le 0.05$), and three-split stability (mean $\pm$ SD and $p_{\mathrm{two}}$ range across three random 20-vs-20 trial splits; under primary-split four-syllable time-resolved averaging STG reaches $+3.3\%$, $p_{\mathrm{two}}=0.025$; $^\dagger$amygdala has $n=4$ patients, 11 contacts).}
\label{tab:s_wholebrain_seeg_12anat}
{\footnotesize\setlength{\tabcolsep}{2.6pt}\renewcommand{\arraystretch}{1.32}
\begin{tabular*}{\textwidth}{@{\extracolsep{\fill}}lrrrrrrr}
\toprule
 & & \multicolumn{2}{c}{Subspace (\% ceil)} & \multicolumn{2}{c}{Primary split ($p_{\mathrm{two}}$)} & \multicolumn{2}{c}{Three-split stability} \\
\cmidrule(lr){3-4}\cmidrule(lr){5-6}\cmidrule(lr){7-8}
Anatomical structure & $n$ (contacts) & $\Pi_{\mathrm{con}}$ & $\Pi_{\mathrm{syn}}$ & Shared & Direct & Mean $\pm$ SD & $p_{\mathrm{two}}$ range \\
\midrule
Superior temporal gyrus (STG) & 13 (83) & +4.8\% & +2.6\% & +2.2\% (0.158) & +2.2\% (0.077) & +2.1$\pm$0.9\% & 0.109--0.487 \\
Middle temporal gyrus (MTG) & 13 (229) & +2.0\% & 0.0\% & +2.0\% (0.192) & +1.6\% (0.179) & +1.8$\pm$0.7\% & 0.117--0.481 \\
Inferior temporal gyrus (ITG) & 13 (316) & +2.6\% & +2.1\% & +0.5\% (0.673) & +1.5\% (0.101) & +0.6$\pm$0.5\% & 0.344--0.895 \\
Temporoparietal junction (TPJ) & 14 (104) & +1.0\% & +0.8\% & +0.2\% (0.881) & +0.8\% (0.568) & +0.1$\pm$0.3\% & 0.802--0.901 \\
Primary auditory cortex (A1) & 10 (21) & +3.8\% & +4.2\% & \ensuremath{-}0.4\% (0.841) & +0.9\% (0.593) & \ensuremath{-}2.3$\pm$2.9\% & 0.011--0.841 \\
Temporal pole & 10 (44) & +3.9\% & +6.2\% & \ensuremath{-}2.4\% (0.385) & +1.5\% (0.483) & +0.1$\pm$2.5\% & 0.332--0.994 \\
\addlinespace[2.5pt]
Inferior frontal gyrus (IFG) & 10 (104) & +4.6\% & +0.6\% & \textbf{+4.0\%} (0.049) & \textbf{+4.1\%} (0.013) & +2.1$\pm$2.1\% & 0.049--0.974 \\
Middle frontal gyrus (MFG) & 11 (93) & +4.9\% & +3.4\% & +1.5\% (0.455) & +0.4\% (0.784) & +1.5$\pm$0.3\% & 0.364--0.534 \\
Sensorimotor cortex & 15 (206) & +1.9\% & +2.1\% & \ensuremath{-}0.2\% (0.880) & +0.8\% (0.460) & +0.2$\pm$0.7\% & 0.503--0.884 \\
Insula & 17 (108) & +2.0\% & +2.0\% & 0.0\% (0.989) & +0.5\% (0.633) & +0.7$\pm$0.9\% & 0.268--0.989 \\
\addlinespace[2.5pt]
Hippocampus & 11 (88) & \ensuremath{-}0.5\% & \ensuremath{-}0.2\% & \ensuremath{-}0.4\% (0.849) & +0.3\% (0.835) & \ensuremath{-}1.2$\pm$0.9\% & 0.286--0.849 \\
Amygdala$^\dagger$ & 4 (11) & \ensuremath{-}1.9\% & +1.5\% & \ensuremath{-}3.4\% (0.627) & \ensuremath{-}1.6\% (0.773) & +2.9$\pm$5.4\% & 0.383--0.627 \\
\bottomrule
\end{tabular*}}
\end{table*}

\begin{table*}[!tbp]
\centering
\caption{Verbatim multi-script stimuli for the 60-language lexical atlas and naturalistic FLORES-200 and CLICS\textsuperscript{3} separate-sentence word spans, with English glosses. Panel A: parallel four-word clauses across eight writing systems (Sequence 1, glossed ``car turns a bend''). Panel B: colexifying versus distinguishing languages on separate FLORES-200 evaluation clauses with sentence indices and character offsets.}
\label{tab:s_multiscript_stimuli_part1}
\IfFileExists{tables/stimuli_part1.pdf}{%
  \includegraphics[width=\textwidth]{tables/stimuli_part1.pdf}%
}{%
  {\footnotesize\setlength{\tabcolsep}{4pt}\renewcommand{\arraystretch}{1.12}
  \begin{tabular*}{\textwidth}{@{\extracolsep{\fill}}lllll}
  \toprule
  Concepts & Language & Script & Relation & Separate sentence \& character offsets \\
  \midrule
  Moon / Month & Persian (fa) & Arabic & Colexify & Sent.\ 90, chars 11--14 vs.\ Sent.\ 85, chars 59--62 \\
  Moon / Month & Indonesian (id) & Latin & Colexify & Sent.\ 90, chars 42--47 vs.\ Sent.\ 85, chars 127--132 \\
  Moon / Month & Swahili (sw) & Latin & Colexify & Sent.\ 90, chars 10--15 vs.\ Sent.\ 85, chars 103--108 \\
  Moon / Month & English (en) & Latin & Distinguish & Sent.\ 90, chars 14--18 vs.\ Sent.\ 85, chars 111--116 \\
  Moon / Month & German (de) & Latin & Distinguish & Sent.\ 90, chars 14--18 vs.\ Sent.\ 85, chars 125--130 \\
  Hand / Arm & Greek (el) & Greek & Colexify & Sent.\ 468, chars 196--200 vs.\ Sent.\ 270, chars 39--43 \\
  Hand / Arm & Georgian (ka) & Georgian & Colexify & Sent.\ 348, chars 52--56 vs.\ Sent.\ 705, chars 151--155 \\
  Hand / Arm & Vietnamese (vi) & Latin & Colexify & Sent.\ 348, chars 68--71 vs.\ Sent.\ 270, chars 32--35 \\
  Hand / Arm & English (en) & Latin & Distinguish & Sent.\ 468, chars 120--124 vs.\ Sent.\ 270, chars 24--27 \\
  Hand / Arm & French (fr) & Latin & Distinguish & Sent.\ 468, chars 163--167 vs.\ Sent.\ 270, chars 31--35 \\
  \bottomrule
  \end{tabular*}}
}
\end{table*}

\begin{table*}[!tbp]
\centering
\caption{Verbatim multi-script stimuli for the 16-language implicational hierarchy and dual-modality human neural corpora, with English glosses. Panel A: reversible thematic-role items across nine sampled languages. Panel B: inflection-matched multi-token verb-phrase items across four sampled languages. Panel C: non-English inanimate gender agreement with prepositional-phrase attractors (Target and Foil in separate columns; * marks ungrammatical foil). Panel D: aligned opening excerpts from \emph{Le Petit Prince} trilingual fMRI stories ($N=112$) and 4 Hz clinical Mandarin SEEG four-syllable clauses ($N=21$).}
\label{tab:s_multiscript_stimuli_part2}
\IfFileExists{tables/stimuli_part2.pdf}{%
  \includegraphics[width=0.84\textwidth]{tables/stimuli_part2.pdf}%
}{%
  {\footnotesize\setlength{\tabcolsep}{4pt}\renewcommand{\arraystretch}{1.12}
  \begin{tabular*}{\textwidth}{@{\extracolsep{\fill}}llll}
  \toprule
  Category & Languages / Scripts & Stimulus source & Key contrast \\
  \midrule
  Role binding (universal) & 16 langs (7 sampled scripts) & 16-language role-binding benchmark & Reversible agent/patient prefix $\to$ patient continuation \\
  Agreement-matched VP & 16 langs (4 sampled scripts) & 16-language multi-token VP benchmark & Matched subject $\to$ animate vs.\ artifact VP \\
  Inanimate gender & French, Spanish, Russian, Hebrew (3 scripts) & 4-language inanimate-gender benchmark & Local \& PP-attractor masculine/feminine predicate \\
  Human fMRI \& SEEG & EN, FR, ZH ($N=112$ + $21$) & \emph{Le Petit Prince} fMRI \& Mandarin SEEG & Naturalistic stories \& 4 Hz four-syllable clauses \\
  \bottomrule
  \end{tabular*}}
}
\end{table*}

We next tested whether midpoint \SubspacePctWidth{}\% sets from \NumOofBrainLangs{} non-Mandarin languages ($k_{\min}=\StepTwoFourSeegKminLow{}$--$\StepTwoFourSeegKminHigh{}$ matched units) fit fast Mandarin SEEG clauses free of story context (Table~\ref{tab:s_seeg_subspace_zones}). Using $|a_u|$ for $\Pi_{\mathrm{con}}$ and signed $a_u$ for $\Pi_{\mathrm{syn}}$ in ceiling-normalized linear-kernel RSA after two-sided UTF-8 length, character, position, and subword controls, non-language controls stayed near baseline. On integrated ($\le\NumSeegHz{}$ Hz, 70--150 Hz) clause-averaged RSA, \ViewA{} beat syntax in association cortex on the primary split under shared ($\StepTwoFourSeegAssocPct{}\%$) and direct projection, and four-syllable averaging extended that lead to perisylvian auditory ($\StepTwoFourSeegSlotAudPct{}\%$) and speech-selective contacts.

In Table~\ref{tab:s_seeg_subspace_zones} (Panels A--B), three checks bounded those results. Signed activations for both sets kept the primary-split direct association lead (shared projection reached significance on split two). All-layer \ViewA{} against all-layer \ViewB{} (keeping overlap and native widths) was near zero, and 160-item ridge overfit syntax in controls.

In Table~\ref{tab:s_wholebrain_seeg_12anat} (Figure~\ref{fig:brain}c), we also broke SEEG down into \NumSeegStructures{} anatomical structures, where IFG reached uncorrected significance on primary-split clause-averaged RSA ($\WbSeegIfgPct{}\%$) and STG did so under four-syllable averaging. On that split under shared projection, we saw the largest \ViewA{} leads in IFG, STG, MTG, and MFG, and association cortex stayed positive in both slow and high-gamma bands (Figure~\ref{fig:causal_diagnostics}b; Table~\ref{tab:s_seeg_subspace_zones}).

\subsection{Association Direction Remains Positive}
\label{app:seeg_splits}
We tested split stability of 40-trial Mandarin SEEG using three random splits into 20-trial halves that share 64--77 of the 100 clauses (Tables~\ref{tab:s_seeg_subspace_zones}, \ref{tab:s_wholebrain_seeg_12anat}). We found positive leads on all three splits in STG, MTG, and association cortex ($\StabSeegAssocMean{}\pm\StabSeegAssocSd{}\%$).

\subsection{Software and Hardware}
\label{app:reproducibility}
We ran every model in unquantized \texttt{bf16}/\texttt{fp32} on an Apple M3 Ultra (512 GB RAM, macOS 15.7.7, Python 3.12.14, PyTorch 2.13.0, \texttt{transformers} 5.12.1, NumPy 2.3.5, SciPy 1.18.1, scikit-learn 1.9.0; seeds archived with our code). Three draws of 10,000 typology or 1,000 fMRI block permutations barely moved results (DMN $\Delta_{\mathrm{TRW}}=\StabLppDmnMean{}\pm\StabLppDmnSd{}$; STS $\StabLppStsMean{}\pm\StabLppStsSd{}$).

\section{Multi-Script Stimulus Examples}
\label{app:stimuli}
Tables~\ref{tab:s_multiscript_stimuli_part1}--\ref{tab:s_multiscript_stimuli_part2} list native-script stimuli in ten scripts (Latin, Cyrillic, Arabic, Hebrew, Devanagari, Hangul, Kana/Kanji, Hanzi, Greek, Georgian) with glosses.

\end{document}